\documentclass[10pt]{article}
\usepackage[preprint]{tmlr}

\usepackage{amsmath,amsfonts,bm}

\def\eqref#1{equation~\ref{#1}}

\def\1{\bm{1}}

\DeclareMathAlphabet{\mathsfit}{\encodingdefault}{\sfdefault}{m}{sl}
\SetMathAlphabet{\mathsfit}{bold}{\encodingdefault}{\sfdefault}{bx}{n}

\newcommand{\E}{\mathbb{E}}

\newcommand{\R}{\mathbb{R}}

\newcommand{\valuespeedup}{90}
\newcommand{\valuetotalgputext}{3,625}
\newcommand{\valuetotalgpunumber}{3624.67}
\newcommand{\valuetotalgpudays}{151}
\newcommand{\hps}{\text{H}_\text{PS}}

\newcommand{\zenodolink}{https://zenodo.org/records/24663562?preview=1\&token=eyJhbGciOiJIUzUxMiJ9.eyJpZCI6ImJkNTNmNzJhLTE0NmItNDcxNy05NTNhLTNlNzM4MGUwZWRjNCIsImRhdGEiOnt9LCJyYW5kb20iOiIwZjFmMGI5MDJmOWQ2MjI5ZTI1ZTliMDliYjlhZTIwZSJ9.2WoAyF3Z2SVa-orNC7j5pO73CyOJE0AEuAmsFxICM0CCkyTjIBRGUMaHjBXyHE4Rn3NIgtksB6Zc2y7F2PtfKQ}

\defcitealias{DHPC2024}{Delft High Performance Computing Centre (DHPC)}

  \newcommand{\impactgithub}{\texttt{https://github.com/AI-for-Infrastructure-Management/imp-act}}
  \newcommand{\impactjaxmarlgithub}{\texttt{https://github.com/AI-for-Infrastructure-Management/imp-act-JaxMARL}}
  \newcommand{\impactepymarlgithub}{\texttt{https://github.com/AI-for-Infrastructure-Management/imp-act-epymarl}}

\usepackage[utf8]{inputenc}
\usepackage[T1]{fontenc}
\usepackage{hyperref}
\usepackage{booktabs}
\usepackage{microtype}
\usepackage{xcolor}
\usepackage{graphicx}
\usepackage{multirow}
\usepackage{makecell}
\usepackage{enumitem}
\usepackage{wrapfig}
\usepackage{etoc}
\usepackage{tcolorbox}
\tcbuselibrary{breakable}
\tcbset{breakable}
\usepackage{fvextra,float,ifthen,calc,etoolbox,xstring,framed}
\usepackage{caption}
\usepackage{titlesec}
\makeatletter
\def\PYG@reset{\let\PYG@it=\relax \let\PYG@bf=\relax%
    \let\PYG@ul=\relax \let\PYG@tc=\relax%
    \let\PYG@bc=\relax \let\PYG@ff=\relax}
\def\PYG@tok#1{\csname PYG@tok@#1\endcsname}
\def\PYG@toks#1+{\ifx\relax#1\empty\else%
    \PYG@tok{#1}\expandafter\PYG@toks\fi}
\def\PYG@do#1{\PYG@bc{\PYG@tc{\PYG@ul{%
    \PYG@it{\PYG@bf{\PYG@ff{#1}}}}}}}
\def\PYG#1#2{\PYG@reset\PYG@toks#1+\relax+\PYG@do{#2}}

\@namedef{PYG@tok@c}{\def\PYG@tc##1{\textcolor[rgb]{0.00,0.50,0.00}{##1}}}
\@namedef{PYG@tok@cp}{\def\PYG@tc##1{\textcolor[rgb]{0.00,0.00,1.00}{##1}}}
\@namedef{PYG@tok@k}{\def\PYG@tc##1{\textcolor[rgb]{0.00,0.00,1.00}{##1}}}
\@namedef{PYG@tok@ow}{\def\PYG@tc##1{\textcolor[rgb]{0.00,0.00,1.00}{##1}}}
\@namedef{PYG@tok@kt}{\def\PYG@tc##1{\textcolor[rgb]{0.17,0.57,0.69}{##1}}}
\@namedef{PYG@tok@nc}{\def\PYG@tc##1{\textcolor[rgb]{0.17,0.57,0.69}{##1}}}
\@namedef{PYG@tok@s}{\def\PYG@tc##1{\textcolor[rgb]{0.64,0.08,0.08}{##1}}}
\@namedef{PYG@tok@gh}{\let\PYG@bf=\textbf}
\@namedef{PYG@tok@gu}{\let\PYG@bf=\textbf}
\@namedef{PYG@tok@ge}{\let\PYG@it=\textit}
\@namedef{PYG@tok@gs}{\let\PYG@bf=\textbf}
\@namedef{PYG@tok@ges}{\let\PYG@bf=\textbf\let\PYG@it=\textit}
\@namedef{PYG@tok@gp}{\let\PYG@bf=\textbf}
\@namedef{PYG@tok@err}{\def\PYG@bc##1{{\setlength{\fboxsep}{\string -\fboxrule}\fcolorbox[rgb]{1.00,0.00,0.00}{1,1,1}{\strut ##1}}}}
\@namedef{PYG@tok@kc}{\def\PYG@tc##1{\textcolor[rgb]{0.00,0.00,1.00}{##1}}}
\@namedef{PYG@tok@kd}{\def\PYG@tc##1{\textcolor[rgb]{0.00,0.00,1.00}{##1}}}
\@namedef{PYG@tok@kn}{\def\PYG@tc##1{\textcolor[rgb]{0.00,0.00,1.00}{##1}}}
\@namedef{PYG@tok@kp}{\def\PYG@tc##1{\textcolor[rgb]{0.00,0.00,1.00}{##1}}}
\@namedef{PYG@tok@kr}{\def\PYG@tc##1{\textcolor[rgb]{0.00,0.00,1.00}{##1}}}
\@namedef{PYG@tok@sa}{\def\PYG@tc##1{\textcolor[rgb]{0.64,0.08,0.08}{##1}}}
\@namedef{PYG@tok@sb}{\def\PYG@tc##1{\textcolor[rgb]{0.64,0.08,0.08}{##1}}}
\@namedef{PYG@tok@sc}{\def\PYG@tc##1{\textcolor[rgb]{0.64,0.08,0.08}{##1}}}
\@namedef{PYG@tok@dl}{\def\PYG@tc##1{\textcolor[rgb]{0.64,0.08,0.08}{##1}}}
\@namedef{PYG@tok@sd}{\def\PYG@tc##1{\textcolor[rgb]{0.64,0.08,0.08}{##1}}}
\@namedef{PYG@tok@s2}{\def\PYG@tc##1{\textcolor[rgb]{0.64,0.08,0.08}{##1}}}
\@namedef{PYG@tok@se}{\def\PYG@tc##1{\textcolor[rgb]{0.64,0.08,0.08}{##1}}}
\@namedef{PYG@tok@sh}{\def\PYG@tc##1{\textcolor[rgb]{0.64,0.08,0.08}{##1}}}
\@namedef{PYG@tok@si}{\def\PYG@tc##1{\textcolor[rgb]{0.64,0.08,0.08}{##1}}}
\@namedef{PYG@tok@sx}{\def\PYG@tc##1{\textcolor[rgb]{0.64,0.08,0.08}{##1}}}
\@namedef{PYG@tok@sr}{\def\PYG@tc##1{\textcolor[rgb]{0.64,0.08,0.08}{##1}}}
\@namedef{PYG@tok@s1}{\def\PYG@tc##1{\textcolor[rgb]{0.64,0.08,0.08}{##1}}}
\@namedef{PYG@tok@ss}{\def\PYG@tc##1{\textcolor[rgb]{0.64,0.08,0.08}{##1}}}
\@namedef{PYG@tok@ch}{\def\PYG@tc##1{\textcolor[rgb]{0.00,0.50,0.00}{##1}}}
\@namedef{PYG@tok@cm}{\def\PYG@tc##1{\textcolor[rgb]{0.00,0.50,0.00}{##1}}}
\@namedef{PYG@tok@cpf}{\def\PYG@tc##1{\textcolor[rgb]{0.00,0.50,0.00}{##1}}}
\@namedef{PYG@tok@c1}{\def\PYG@tc##1{\textcolor[rgb]{0.00,0.50,0.00}{##1}}}
\@namedef{PYG@tok@cs}{\def\PYG@tc##1{\textcolor[rgb]{0.00,0.50,0.00}{##1}}}

\def\PYGZbs{\char`\\}
\def\PYGZus{\char`\_}
\def\PYGZob{\char`\{}
\def\PYGZcb{\char`\}}

\def\PYGZam{\char`\&}
\def\PYGZlt{\char`\<}
\def\PYGZgt{\char`\>}
\def\PYGZsh{\char`\#}
\def\PYGZpc{\char`\%}

\def\PYGZhy{\char`\-}

\def\PYGZdq{\char`\"}

\makeatother
\usepackage{dsfont}
\fvset{fontsize=\small, breaklines=false}

\title{IMP-act: JAX-Accelerated Multi-Agent Reinforcement Learning  Benchmarks for Scaling Infrastructure Management Planning}

\makeatletter\@ifundefined{iflatexml}{\newif\iflatexml}{}\makeatother
\iflatexml
\author{%
  \name Daniel Hettegger\thanks{Equal contribution: Daniel Hettegger, Prateek Bhustali and Pablo G. Morato. Equal supervision: Daniel Straub, Konstantinos G. Papakonstantinou and Charalampos P. Andriotis.} \email daniel.hettegger@tum.de \\
  \addr Technical University of Munich
  \AND
  \name Prateek Bhustali \email p.bhustali@tudelft.nl \\
  \addr Delft University of Technology
  \AND
  \name Pablo G. Morato \email pgmd@build.aau.dk \\
  \addr Aalborg University
  \AND
  \name Ziead Metwally \email z.metwally@tudelft.nl \\
  \addr Delft University of Technology
  \AND
  \name Daniel Koutas \email daniel.koutas@tum.de \\
  \addr Technical University of Munich
  \AND
  \name Giacomo Arcieri \email garcieri@ethz.ch \\
  \addr ETH Zurich
  \AND
  \name Nandar Hlaing \email nandar.hlaing@vub.be \\
  \addr Vrije Universiteit Brussel
  \AND
  \name Ashmita Bhattacharya \email a.bhattacharya@psu.edu \\
  \addr The Pennsylvania State University
  \AND
  \name Daniel Straub \email straub@tum.de \\
  \addr Technical University of Munich
  \AND
  \name Konstantinos G. Papakonstantinou \email kpapakon@psu.edu \\
  \addr The Pennsylvania State University
  \AND
  \name Charalampos P. Andriotis \email c.p.andriotis@tudelft.nl \\
  \addr Delft University of Technology}
\else
\author{%
  \begin{tabular*}{\textwidth}{@{}>{\normalfont\bfseries}l@{\extracolsep{\fill}}>{\normalfont\small\itshape}l>{\normalfont\small\itshape}l@{}}
    Daniel Hettegger\thanks{Equal contribution; \textsuperscript{$\sharp$}Equal supervision.} & Technical University of Munich & daniel.hettegger@tum.de \\
    Prateek Bhustali\textsuperscript{\normalfont$\ast$} & Delft University of Technology & p.bhustali@tudelft.nl \\
    Pablo G. Morato\textsuperscript{\normalfont$\ast$} & Aalborg University & pgmd@build.aau.dk \\
    Ziead Metwally & Delft University of Technology & z.metwally@tudelft.nl \\
    Daniel Koutas & Technical University of Munich & daniel.koutas@tum.de \\
    Giacomo Arcieri & ETH Zurich & garcieri@ethz.ch \\
    Nandar Hlaing & Vrije Universiteit Brussel & nandar.hlaing@vub.be \\
    Ashmita Bhattacharya & The Pennsylvania State University & a.bhattacharya@psu.edu \\
    Daniel Straub\textsuperscript{$\sharp$} & Technical University of Munich & straub@tum.de \\
    Konstantinos G. Papakonstantinou\textsuperscript{$\sharp$} & The Pennsylvania State University & kpapakon@psu.edu \\
    Charalampos P. Andriotis\textsuperscript{$\sharp$} & Delft University of Technology & c.p.andriotis@tudelft.nl
  \end{tabular*}}
\fi

\usepackage{array}
\makeatletter
\newcommand{\arxivneedspace}[1]{\par\penalty-100\begingroup\setlength{\dimen@}{#1}\dimen@ii\pagegoal\advance\dimen@ii-\pagetotal\ifdim\dimen@>\dimen@ii\ifdim\dimen@ii>\z@\vfil\fi\break\fi\endgroup}
\makeatother
\newcommand{\anywhereurl}[1]{{\def\UrlBreaks{\do\/\do\.\do\-\do\_\do\=\do\&\do\?\do\a\do\b\do\c\do\d\do\e\do\f\do\g\do\h\do\i\do\j\do\k\do\l\do\m\do\n\do\o\do\p\do\q\do\r\do\s\do\t\do\u\do\v\do\w\do\x\do\y\do\z\do\A\do\B\do\C\do\D\do\E\do\F\do\G\do\H\do\I\do\J\do\K\do\L\do\M\do\N\do\O\do\P\do\Q\do\R\do\S\do\T\do\U\do\V\do\W\do\X\do\Y\do\Z\do\0\do\1\do\2\do\3\do\4\do\5\do\6\do\7\do\8\do\9}\url{#1}}}
\begin{document}

\maketitle

\begin{abstract}
Infrastructure management planning (IMP) poses significant challenges for multi-agent reinforcement learning (MARL) due to the complexity of system-level interactions among components, large-scale decision domains, and global signals in objectives and constraints.
Existing MARL environments rarely capture all these aspects systematically at the scale necessary for real-world implementation.
To address this gap, we introduce IMP-act, a suite of multi-agent environments that model the interaction between maintenance actions and traffic dynamics in multi-component transportation networks under global budget constraints.
Implemented in JAX, our environments achieve up to \valuespeedup \(\times\) speedup in training time compared to their equivalent NumPy/PyTorch implementations, enabling efficient experimentation at scale.
We leverage this computational efficiency to benchmark state-of-the-art MARL algorithms against expert-based heuristic baselines in environments with up to 178 agents.
Our results show that MARL methods can outperform the heuristic baselines, especially when agents need to coordinate maintenance actions under finite budgets.
However, as the environment size increases, MARL algorithms exhibit greater performance variability and sometimes converge to suboptimal policies.
To further examine the limitations exhibited by MARL policies, we introduce a budget-aware action-selection strategy that prioritizes local maintenance actions when the cost of a proposed joint action exceeds the available global budget.
This budget-aware policy generally results in higher expected returns compared to the evaluated MARL policies, underscoring remaining challenges and the need for methodological advances in multi-agent learning, particularly under global constraints and network-wide interdependencies.
The IMP-act benchmark suite is publicly available at \impactgithub.
\end{abstract}
\clearpage

\begin{figure}[t]
    \centering
    \includegraphics[width=\linewidth]{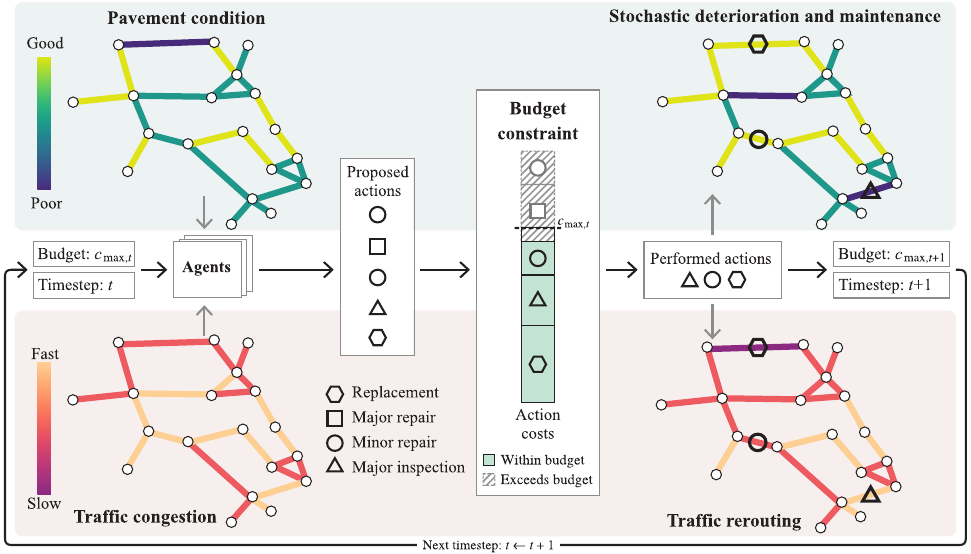}
    \caption{IMP-act environment dynamics. Each agent is tasked with managing a segment of a road network over a finite horizon while operating under a shared global budget. Agents must coordinate their maintenance actions to minimize travel delays and long-term maintenance costs. In the absence of timely intervention, road segments degrade stochastically, eventually triggering costly forced replacements and long traffic delays. IMP-act environments capture the effects of deferred maintenance, partial observability, and complex system-level effects that require coordination.}
    \label{fig:imp_act_dynamics}
\end{figure}
\section{Introduction}
Multi-agent reinforcement learning (MARL) has shown promise for scalable control of real-world systems characterized by large-scale, complex dynamics, partial observability, and long planning horizons.
Its empirical success in complex environments \citep{samvelyan2019starcraft,bard2020hanabi} when learning \textit{tabula rasa}, i.e., learning from scratch without any prior knowledge, has fostered its adoption in many domains including autonomous driving \citep{kazemkhani2025gpudrive}, energy management \citep{citylearn2020}, automated scheduling \citep{mohanty2020flatland}, and maintenance planning \citep{saifullah2024multi,leroy2023imp}.
Yet, scaling MARL to large systems remains difficult due to multi-agent learning pathologies, such as multi-agent credit assignment, equilibrium selection, and non-stationarity \citep{albrecht2024marl,Matignon2012IndependentRL}.

Infrastructure management planning (IMP) is a particularly challenging application domain that exhibits many difficulties inherent to real-world decision-making. In IMP, the goal is to develop long-term maintenance policies for large-scale, deteriorating infrastructure, such as roads, bridges, and wind turbines, to control their safety and operational performance \citep{de2020review, frangopol2007maintenance, papakonstantinou2014planning}. The challenges stem from stochastic deterioration, limited observability of accumulated damage, imperfect damage models, component heterogeneity, global reward and constraint signals, and the need to coordinate interventions across many interdependent components. To manage these complexities, agencies rely on \textit{decision-support frameworks} built around deterioration and performance models to guide long-term planning.
Because the effects of maintenance actions are uncertain and delayed, simulation environments serve as the primary means to search for optimal solutions and assess the quality of alternative policies.
Through such environments, agencies can compare plans before implementation by estimating future risks, costs, and performance. These practices have informed the development of benchmark environments, which focus on system-level risk, correlated deterioration across components, redundancy, and campaign-level cost models \citep{leroy2023imp, BHUSTALI2026113536}. While these elements already induce non-trivial system-level effects that challenge independent agents, crucial real-world aspects such as global resource constraints and interdependencies in large-scale networks remain largely unexplored in existing benchmarks.

To address this gap, we introduce IMP-act, an open-source suite of multi-agent environments for infrastructure management planning in real-world road networks. These environments capture system-level effects induced by the interplay between maintenance interventions, network traffic dynamics, and global budget constraints, as shown in Figure~\ref{fig:imp_act_dynamics}.
Simulating such large-scale environments with complex interdependencies is computationally intensive and requires high-throughput execution for effective training and evaluation. To overcome this computational challenge, we implement the environments in JAX, formulating both the deterioration dynamics and the network-wide traffic assignment as array operations that can be just-in-time compiled and executed on hardware accelerators.
As a result, our JAX implementation achieves up to a \valuespeedup$\times$ speedup in training compared to its equivalent NumPy/PyTorch versions.
The IMP-act suite includes 37 network environments with up to 1,090 agents, each provided under four distinct budget configurations.
To facilitate accessibility and compatibility with PyTorch-based MARL libraries, such as EPyMARL \citep{papoudakis2020benchmarking} and MARLlib \citep{hu2023marllib}, we also include a functionally equivalent NumPy-based implementation.

We benchmark established MARL algorithms (i.e., VDN, QMIX, MAPPO, and IPPO) by integrating IMP-act with the JaxMARL library \citep{flair2023jaxmarl}. These algorithms span value-based and policy-gradient methods and represent commonly adopted baselines in the MARL literature~\citep{bettini2024benchmarl,papoudakis2020benchmarking,leroy2023imp}. To contextualize their performance, we also evaluate heuristic policies that are representative of engineering decision-making practice~\citep{bismut2021optimal,de2020review}.
We additionally investigate the effects of tighter budget constraints on MARL performance.
In the \texttt{Cologne} network, a representative environment that strikes a balance between size and computational efficiency, we evaluate four budget configurations and observe that performance gains over the heuristic baseline decrease as resource constraints become more restrictive.
This analysis reveals that the resource constraints constitute a critical system effect and highlights the coordination limitations of the evaluated MARL methods.
We further investigate this by applying a post-training budget-aware action selection mechanism to trained policies: when the cost of a proposed joint action exceeds the available budget, the budget-aware strategy prioritizes local actions by their Q-value-to-cost ratios and selects a subset that fits within the budget.
In all budget-constrained environments, the post-training budget-aware strategy outperforms its corresponding MARL policy, indicating that the trained policies do not adequately coordinate the allocation of the shared budget across agents.
This limitation motivates the further development of MARL methods capable of effective coordination under system-level effects.

Our main contributions can be summarized as follows:
\begin{itemize}
    \item We introduce IMP-act, a suite of multi-agent environments for infrastructure management planning in large-scale real-world transportation networks. These environments capture the interplay between stochastic deterioration, traffic dynamics, and global budget constraints, leading to MARL coordination challenges.
    \item To enable scalable experimentation, we implement IMP-act in JAX, with accelerator-optimized computations, achieving up to \valuespeedup$\times$ speedups in training over equivalent NumPy/PyTorch versions. Without such efficiency, evaluating MARL methods in these large-scale environments would be computationally infeasible.
    \item We benchmark established MARL algorithms against expert-based heuristic policies, showing that MARL generally surpasses the heuristic baselines in finite-budget environments. However, a post-training budget-aware strategy outperforms most trained policies in these environments, revealing the limitations of the evaluated MARL algorithms in coordinating actions across agents under global budget constraints.
\end{itemize}
\section{Related work}
\paragraph{MARL environments and benchmarks}
Benchmarking in MARL is primarily centered around game-based simulators, as they offer controlled settings to evaluate coordination, scalability, and optimality. The multi-particle environment (MPE) \citep{lowe2017multi} provides a lightweight framework for testing cooperative and competitive interactions. SMAC \citep{samvelyan2019starcraft} and SMACv2 \citep{ellis2023smacv2} feature complex, strategy-based tasks that require agent collaboration, while the Hanabi Challenge \citep{bard2020hanabi} evaluates implicit communication in a cooperative card game. Google Research Football \citep{kurach2020google} introduces a physics-driven football simulator for multi-agent coordination, and the multi-agent MuJoCo environment \citep{peng_facmac_2021} enables MARL evaluation in high-dimensional continuous-control tasks in robotics. Libraries such as EPyMARL \citep{papoudakis2020benchmarking}, JaxMARL \citep{flair2023jaxmarl}, Mava \citep{de2021mava}, and BenchMARL \citep{bettini2024benchmarl} support this ecosystem by providing open-source implementations of established MARL algorithms, enabling systematic evaluation across diverse benchmarks. Although effective for controlled evaluation, these benchmark environments do not often reflect the complexity and constraints of real-world systems. To address this limitation, recent work has developed domain-specific environments and benchmarks to evaluate MARL methods in autonomous driving \citep{kazemkhani2025gpudrive}, energy management \citep{citylearn2020}, automated scheduling \citep{mohanty2020flatland}, and infrastructure management planning \citep{saifullah2024multi,leroy2023imp,BHUSTALI2026113536}.
\paragraph{Expert-based heuristic policies for infrastructure management planning}
Heuristic policies consist of decision rules for planning inspections and maintenance of deteriorating infrastructure.
For example, a periodic rule may schedule inspections at fixed intervals, while a condition-based rule may prescribe repairs when the damage detected during an inspection exceeds a specified threshold \citep{Luque2019Risk-basedNetworks,bismut2021optimal}.
In early work on risk-based inspection planning, \citet{faber1992optimal} consider the costs of system failure, inspections, and repairs when planning inspections for offshore structural components.
\citet{straub2005risk} formulate risk-based inspection planning by additionally accounting for dependencies among components.
To efficiently optimize inspection and repair decision rules, \citet{Luque2019Risk-basedNetworks} search over a predefined set of heuristic policies, relying on dynamic Bayesian networks and Monte Carlo simulation to identify the policy with the lowest expected cost.
\citet{bismut2021optimal} extend this approach by reoptimizing the parameters of the predefined heuristic decision rules in response to inspection outcomes.
Optimizing the parameters of such heuristic decision rules is computationally tractable, but it restricts the search to a bounded, predefined policy space that may preclude optimal strategies \citep{papakonstantinou2014planning,morato2022optimal,hlaing2022inspection}.
Stochastic control methods based on Markov decision processes (MDPs) and partially observable MDPs (POMDPs) can instead find optimal maintenance and inspection policies under uncertainty and partial information \citep{morato2022optimal,papakonstantinou2014planning,papakonstantinou2014planning2}.
For large multi-component systems, however, exact value iteration can become impractical because the joint state, observation, and action spaces grow exponentially with the number of components \citep{BHUSTALI2026113536}.
These limitations motivate the development of scalable methods for identifying infrastructure management policies beyond a predefined set of heuristic rules.

\paragraph{MARL for infrastructure management planning}
Deep reinforcement learning addresses the computational challenge of identifying policies for large-scale systems by leveraging neural networks to approximate policies and value functions, and MARL extends these capabilities to decentralized decision-making, with each agent selecting maintenance actions for one or more infrastructure components.
MARL methods have increasingly been applied to infrastructure management planning \citep{andriotis2019managing,andriotis2021deep,arcieri2023bridging,morato2023inference,hettegger2023investigation,arcieri2024pomdp,BHUSTALI2026113536}, including transportation asset management \citep{zhou2022reinforcement,zhang2024multi,nguyen2022weighted,do2024multi,nguyen2022artificial,saifullah2024multi,bhattacharya2024deep,lai2024synergetic}.

Infrastructure management planning involves interdependent multi-component systems whose deterioration is only partially observable through inspections, and their maintenance must be planned under a shared budget.
Prior environments in this domain capture only a subset of these complexities.
\citet{BHUSTALI2026113536} introduce inspection and maintenance planning benchmark environments based on $k$-out-of-$n$ systems, for which optimal policies can be computed and serve to measure optimality gaps of MARL algorithms.
Computing these optimal policies restricts the environments to small systems of up to four components, and the benchmarks do not impose global budget constraints.
In contrast, we evaluate MARL methods on IMP-act's large-scale road networks, where agents must coordinate maintenance actions across components under a shared budget.
To investigate the scalability of cooperative MARL methods, \citet{leroy2023imp} introduce IMP-MARL, a suite of environments in which agents coordinate maintenance actions to control system failure risk while sharing campaign costs.
In IMP-act, however, coordination is required because a shared budget constrains which maintenance actions can be undertaken jointly and local interventions can lead to network-wide effects by redirecting traffic onto other road segments.
Whereas IMP-MARL includes environments with up to 100 agents, IMP-act includes road networks with more than 1,000 agents, and its JAX implementation enables end-to-end GPU-accelerated training.
With a focus on \emph{offline} reinforcement learning, \citet{wangInfraRLBenchmarkConstrained} develop InfraRL, a benchmark for maintenance planning under resource constraints on bridge networks. In InfraRL, a static dataset is curated with state--action--reward trajectories derived from the U.S.\ National Bridge Inventory, with recorded bridge condition ratings modeled as observed states. Agents are trained on these trajectories without online exploration, whereas IMP-act supports \emph{online} MARL through interaction with a simulated road network derived from real-world data in which the underlying component states are only partially observable.
Through this interaction, agents can generate and learn from new trajectories by selecting alternative joint maintenance actions and observing their outcomes.

Closer to our setting, \citet{saifullah2024multi} study maintenance planning for a large road network under global budget constraints. Their traffic effects, however, are captured only locally through a road user cost model. To realistically model traffic dynamics during maintenance, IMP-act replaces this local model with a network-wide traffic assignment simulation. This exposes the emergent, non-local congestion caused by traffic rerouting, which requires coordination across distant agents. Most importantly, IMP-act is fast despite the dynamic traffic assignment. Experiments in \citet{saifullah2024multi} on a 96-agent network required 8--9 days on a 96-core CPU, whereas IMP-act trains a larger 178-agent network, including traffic assignment, in approximately 6 hours on a single GPU. This speed stems from the JAX implementation, which makes research at this scale tractable. Our environments are built on a Europe-wide highway dataset, from which environments at further scales can be generated beyond the country-level environments IMP-act already provides.
\section{Background}
\label{background}
A cooperative multi-agent problem can be modeled as a decentralized partially observable Markov decision process (Dec-POMDP) defined by the tuple
\(
\langle S,\, U,\, P,\, r,\, Z,\, O,\, n,\, \gamma \rangle
\)
\citep{rashid2018qmix}.
Here, \(s\in S\) is the state of the environment.  At each time step, each agent \(a\in A:=\{1,\dots,n\}\) selects an action \(u^a\in U\), resulting in the joint action \(\boldsymbol{u}\in U^n\).  The environment then transitions according to
\(
P(s'\mid \boldsymbol{u},s) : S \times U^n \times S \to [0,1].
\)
All agents share a common reward function \(r(s,\boldsymbol{u}):S\times U^n\to\mathbb R\), and \(\gamma\in[0,1)\) is the discount factor.
Under partial observability, each agent receives an individual observation \(z^a\in Z\), drawn from
\(
O(s,\boldsymbol{u},z^a):S \times U^n \times Z \to [0,1].
\)
Agent \(a\) maintains an action‐observation history up to time \(t\),
\(
\tau^a_t=(z^a_0,u^a_0,z^a_1,\dots,u^a_{t-1},z^a_t) \in \mathcal{T}:= (Z \times U)^* \times Z
\),
on which it conditions a policy \(\pi^a(u^a_t\mid\tau^a_t):U \times \mathcal{T} \to [0,1]\). The joint policy, \(\pi\), has an associated action–value function
\(
Q^\pi(\boldsymbol{\tau}_t,\boldsymbol{u}_t)
=\mathbb E_{s_{t:\infty},\,\mathbf{z}_{t+1:\infty},\,\boldsymbol{u}_{t+1:\infty}}
\bigl[\,R_t\mid \boldsymbol{\tau}_t,\boldsymbol{u}_t\bigr],
\)
where \(R_t=\sum_{i=0}^\infty\gamma^i r_{t+i}\) is the discounted return, and \(\boldsymbol{\tau}_t := (\tau^1_t, \ldots, \tau^n_t)\) is the joint action-observation history.

\section{IMP-act}
\label{sec:imp_act_env}

\begin{figure}
    \centering
    \includegraphics[width=\linewidth]{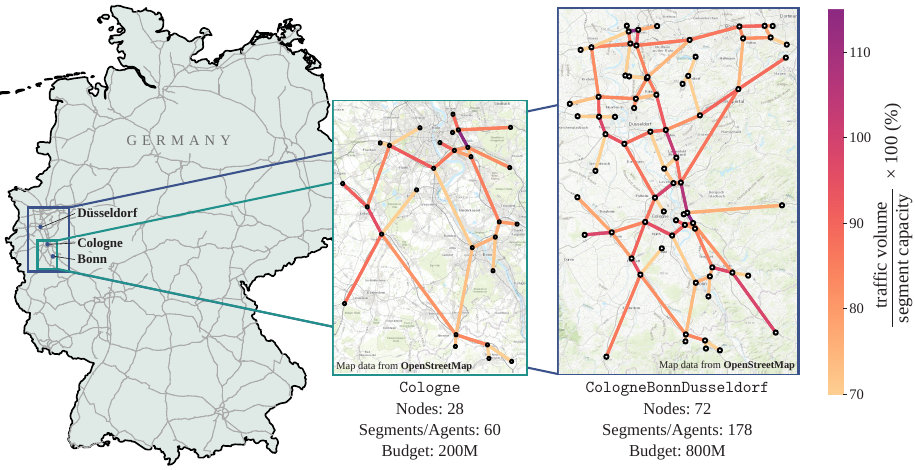}
    \caption{IMP-act provides a suite of road-network environments, incorporating empirical traffic demand and topologies together with stochastic road deterioration dynamics. We benchmark algorithms on three representative maps: \texttt{ToyExample} (12 agents), \texttt{Cologne} (60 agents), and \texttt{CologneBonnDusseldorf} (178 agents), covering small, medium, and large networks with distinct topology, demand patterns, and budget constraints. Beyond these maps, IMP-act includes 34 default country-level environment configurations automatically derived from \citet{speth_synthetic_2022}.
}
    \label{fig:imp_act_maps}
\end{figure}

IMP-act is a suite of cooperative multi-agent reinforcement learning (MARL) environments for infrastructure management planning in large-scale, real-world road networks.
The objective is to minimize cumulative maintenance costs and traffic delays over a finite time horizon, subject to a global budget constraint.
Although IMP can, in principle, be cast as a single-agent problem in which a centralized controller assigns actions to every road segment, the resulting high-dimensional state, observation, and action spaces render fully centralized approaches computationally prohibitive.
We thus formalize the task as a cooperative multi-agent planning problem: each road segment is controlled by an agent, and all agents seek to minimize the shared objective.
At the component level, segments deteriorate according to a stochastic damage model, while at the system level, travel times and traffic delays are computed.
As illustrated in Figure \ref{fig:imp_act_dynamics}, IMP-act captures damage evolution and segment traffic capacity as functions of agents’ actions.
An effective policy in IMP-act must prioritize inspection and repair actions within the available budget.
Forgoing repairs accelerates deterioration, eventually requiring costly corrective interventions and causing substantial traffic delays.
Conversely, overly frequent interventions exhaust the budget prematurely, leaving the network unmaintained and ultimately triggering expensive corrective actions.
Learning policies that balance these trade-offs under a global budget constitutes a challenging cooperative planning problem.
Progress in MARL and heuristic planning methods on IMP-act is thus expected to translate directly to improvements in real-world infrastructure management.

\paragraph{IMP-act maps}
In this work, we thoroughly evaluate three maps: \texttt{ToyExample}, \texttt{Cologne}, and \texttt{CologneBonnDusseldorf}.
Each map is defined by a road network modeled as a graph, with edges representing road segments.
While \texttt{ToyExample} features 12 segments, making it suitable for introductory experiments and testing, \texttt{Cologne} and \texttt{CologneBonnDusseldorf} contain 60 and 178 road segments, respectively, and represent real-world road networks derived from a publicly available European transportation network dataset \citep{speth_synthetic_2022}.
Because these networks include both redundant and critical segments, minimizing global traffic delays is intrinsically challenging.
Figure~\ref{fig:imp_act_maps} depicts each map’s geographic position, network topology, and key characteristics.
Although \texttt{CologneBonnDusseldorf} already exceeds the scale addressed by most cooperative MARL benchmarks, IMP-act also provides default configurations for 34 countries derived from the same dataset \citep{speth_synthetic_2022}, including networks with up to 1{,}090 agents.
Additional details can be found in Appendix~\ref{app:imp_act_maps}.
We also include scripts and documentation to generate new IMP-act environments by extracting road topologies and traffic attributes from the same data source, enabling experiment scaling to alternative regions without additional preprocessing.

\paragraph{States and observations}
Agents do not receive perfect information about the damage condition of road segments and instead reason based on a probability distribution over 5 discrete damage states (i.e., from good to poor condition). Additionally, agents observe the normalized time step and the remaining global budget.
Optionally, segment-level features, such as length, base traffic volume, and base capacity, can be included in the observation space, together with agent identifiers (e.g., one-hot, binary, or sinusoidal encodings).
It is worth noting that in large-scale environments, such as \texttt{CologneBonnDusseldorf}, one-hot encoded agent identifiers can lead to high-dimensional observations.
During training, centralized information is available as a concatenation of agent observations.
Although road damage states are also simulated, they are not directly observable by agents, but can potentially be used during training.

\paragraph{Actions}
Over a 50-year horizon, agents must annually choose among five discrete actions: \texttt{routine inspection}, \texttt{high-fidelity inspection}, \texttt{minor repair}, \texttt{major repair}, and \texttt{replacement}.
These actions influence road segment deterioration and traffic conditions. Inspections update the probability distribution over a segment’s damage condition from received data, with high-fidelity inspections yielding more accurate information than the less costly routine inspections. A segment’s damage condition can be improved by executing minor or major repairs or a full replacement.
The extent of improvement depends on the type of maintenance action, with more extensive actions incurring higher costs.
If the most severe damage state is observed for a segment in two consecutive time steps, a corrective replacement is automatically enforced.
In terms of traffic conditions, repairs and replacements reduce segment capacity and increase base travel time, potentially causing traffic delays.
Proposed agent actions are executed if their total cost does not exceed the available global budget; otherwise, a random subset of the proposed actions is executed until the remaining budget is insufficient, after which the remaining actions are replaced by routine inspections.
In line with standard practice, the cost of routine inspections for the remainder of the budget cycle is reserved from the global budget, allowing these inspections to be executed regardless of the budget available for other actions. Forced corrective replacements are likewise executed even if the budget is exhausted.
Details on the environment dynamics are provided in Appendix \ref{app:env_details}.

\paragraph{Rewards}
The reward model combines local maintenance costs (i.e., inspections, repairs, and replacements) and global traffic-related costs from travel-time delays.
We scalarize these terms using a specific weight chosen so that both components have approximately equal magnitude.
Concretely, we estimate the weight by applying one replacement action to each segment in isolation, measuring (i) the resulting maintenance cost and (ii) the change in total travel time relative to the travel time without interventions, and setting the weight proportional to the absolute ratio of the mean maintenance cost to the mean travel-time change across segments (details in Appendix~\ref{app:reward_model}).
At the final time step, a terminal reward is incurred based on the damage condition of all road segments in the network.
This non-positive terminal reward penalizes deteriorated road conditions and incentivizes agents to maintain road segments in good condition at the end of the horizon.
For an episode with finite horizon \(t_h\), the discounted return is:
\begin{equation}
\label{eq:cum_disc_reward}
R_0
\;=\;
\sum_{t=0}^{t_h-1}
\gamma^{t}\,\Bigl(
      r^{\text{mnt}}_t
      +
      \eta\,r^{\text{delay}}_t
      \Bigr)
\;+\;
\gamma^{t_h}\,r^{\text{term}}_{t_h},
\end{equation}
where
\(r^{\text{mnt}}_t\) is the maintenance reward, defined as the negative cost of the maintenance actions executed at step \(t\);
\(r^{\text{delay}}_t\) is the traffic–delay reward, defined as the negative increase in total travel time relative to the base travel time;
\(\eta > 0\) weights the traffic-delay reward relative to the maintenance reward;
and \(r^{\text{term}}_{t_h} \le 0\) is the terminal reward based on the damage condition of road segments at the last time step.

\paragraph{Global budget constraint and traffic assignment}
At each decision step \(t\), the environment holds a global budget for preventive maintenance, \(c_{\text{max},t}\), that resets to a constant fixed value \(\bar c\) every \(B\) steps.
All maps admit both an \emph{unconstrained} configuration
(\(\bar c = \infty\)) and a \emph{budget-constrained} configuration with finite \(\bar c\).
Budget levels are derived from rollout statistics of a heuristic policy executed in the unconstrained configuration.
Specifically, per-period maintenance costs are aggregated over multiple rollouts, and selected quantiles of the resulting empirical cost distribution define representative budget levels (e.g., moderate, limited, and critical).
Further details are provided in Appendix~\ref{app:budget_details}.
In addition to evaluating unconstrained variants for all maps, we consider multiple budget configurations for the \texttt{Cologne} map, ranging from moderate to severely limited budgets, to examine performance under increasing resource scarcity.
After maintenance, each road segment \(e\) is assigned an updated Bureau-of-Public-Roads travel-time function
\(
  t_e(v_e) \;=\; t_e^{0} + k_e\,v_e^{\beta},
\)
where \(v_e\) is the flow on segment \(e\) and \(\beta>1\) is the congestion
exponent \citep{sheffi1985urban,bpr1964traffic}.
The segment's base travel time \(t_e^{0}\) and its congestion coefficient \(k_e\)
depend on updated traffic conditions influenced by maintenance.
Solving the traffic-assignment problem yields the \emph{traffic volume vector}~$\mathbf v_t$ (details in Appendix \ref{subsec:traffic_modeling}).
We formulate the reward component associated with traffic delays by comparing total travel time \(T_{\text{TA}}(\mathbf v_t)\) with the total travel time without maintenance interventions, \(T_{\text{TA}}(\mathbf v^{\star})\), resulting in \(
  r^{\text{delay}}_t
  \;=\;
  T_{\text{TA}}(\mathbf v^{\star}) - T_{\text{TA}}(\mathbf v_t).
\)
This makes the overall reward a nonlinear, typically non-convex, function of the joint maintenance actions.

\paragraph{Implementation}
In addition to the system-effect challenges inherent to IMP-act, large road networks containing many segments impose substantial computational demands that impede efficient simulation and evaluation.
To support compatibility with existing MARL libraries while enabling computationally efficient simulations, we provide two implementations: a NumPy version, interoperable with established MARL libraries, such as EPyMARL \citep{papoudakis2020benchmarking}, and a JAX version, compatible with JAX-accelerated frameworks, including JaxMARL \citep{flair2023jaxmarl} and Mava \citep{de2021mava}.
The NumPy implementation offers an easily operable codebase, whereas the JAX implementation delivers speedups on both CPUs and GPUs through just-in-time compilation and device-level parallelism.
Without efficient parallel simulations, training competitive policies in the \texttt{CologneBonnDusseldorf} environment becomes computationally expensive, given the millions of environment steps required.
In Appendix \ref{app:compute_details}, we report the achieved computational speedups.
\section{Experimental Protocol}
\label{sec:experimental_protocol}

\paragraph{Algorithms}
To investigate the performance of MARL algorithms in the introduced IMP-act environments, particularly in terms of scalability and coordination under global constraints, we benchmark established algorithms available in the JAX-accelerated JaxMARL library \citep{flair2023jaxmarl}: VDN \citep{sunehag2018value}, QMIX \citep{rashid2018qmix}, MAPPO \citep{yu2021surprising}, and IPPO \citep{wittIndependentLearningAll2020}.
Since coordination under a shared budget requires attributing the shared reward to the actions of individual agents, these algorithms are selected to represent different mechanisms for multi-agent credit assignment: value decomposition (VDN and QMIX), a centralized critic (MAPPO), and independent learning (IPPO).
Further details on the investigated algorithms are provided in Appendix~\ref{app:algorithms}.
\paragraph{Expert-based heuristic baselines}
\label{sec:epert-based-heuristic-baselines}
To contextualize the performance of MARL algorithms, we compare them against expert-based heuristic policies that reflect common engineering practice \citep{Luque2019Risk-basedNetworks,bismut2021optimal}.
These policies consist of a set of predefined decision rules whose parameters are optimized to maximize expected return.
Among the heuristics evaluated, the best-performing one is the prioritized segment-based policy, $\hps$, which conducts high-fidelity inspections at an optimized interval and executes minor repairs when an inspection outcome reaches an optimized condition threshold.
When the cost of the proposed actions exceeds the available budget, $\hps$ prioritizes them according to a segment-based criterion selected per environment, such as traffic volume, segment length, or action cost.
The inspection interval, repair threshold, and prioritization criterion are optimized jointly by evaluating each combination over 10{,}000 episodes and selecting the one that maximizes the expected return.
Further details on $\hps$ and the other heuristics evaluated are provided in Appendix~\ref{app:heuristics}.

\paragraph{Benchmark maps and global budget configurations}
We evaluate all algorithms on three IMP-act maps of increasing scale: \texttt{ToyExample} (12 agents), \texttt{Cologne} (60 agents), and \texttt{CologneBonnDusseldorf} (178 agents).
Larger maps entail more agents sharing the budget and typically more widespread traffic rerouting, making coordination increasingly demanding.
For each map, we examine multiple IMP-act environment configurations that share the same topology, traffic demand, and deterioration dynamics, and differ only in the specification of the global budget.
Concretely, we consider both an unconstrained budget configuration, in which preventive maintenance actions are not limited by a global budget, and a budget-constrained configuration that enforces a shared budget constraint across all agents.
To further characterize sensitivity to resource scarcity, we analyze the \texttt{Cologne} environment under multiple budget constraints, ranging from unconstrained to moderate (300M), limited (200M), and critical (150M) budget levels.

\paragraph{Performance metric}
The performance metric for evaluating policies in IMP-act environments is the expected sum of rewards, $\mathbb{E} \left[ R_0^\pi \right]$, referred to as the expected return. We estimate it as the mean return over 10,000 evaluation episodes and compute a 95\% confidence interval through bootstrapping.
To consistently compare algorithms across environments, we normalize the results by the expected return of the expert-based heuristic policy $\text{H}_\text{PS}$:
\begin{equation}
\label{eq:normalized_return}
\Delta \bar{R}^{\pi}_0
  = \frac{\mathbb{E}[R_{0}^{\pi}]
            - \mathbb{E}[R_{0}^{\text{H}_\text{PS}}]}
           {\bigl\lvert \mathbb{E}[R_{0}^{\text{H}_\text{PS}}] \bigr\rvert}.
\end{equation}

\paragraph{Training and evaluation protocol}
We tune and evaluate all algorithms in three stages: pilot runs, hyperparameter tuning, and evaluation runs (details in Appendix~\ref{app:experimental_protocol_details}).
The pilot runs for the three IMP-act maps characterize the convergence behavior of the algorithms and inform the training budgets.
For hyperparameter tuning, we define a discrete search space per algorithm, with ranges based on the respective algorithm papers and previous benchmarks \citep{papoudakis2020benchmarking,flair2023jaxmarl}.
We randomly sample 50 hyperparameter configurations from this space and train each in the constrained \texttt{Cologne} environment with three seeds.
Each run is evaluated at 100 approximately equally spaced checkpoints, using 1{,}000 episodes per checkpoint.
For each configuration, we determine the highest expected return across checkpoints in each run and compute the mean of these values over the three seeds.
The configuration with the highest mean is selected for each algorithm.
We then train the selected configuration in every environment for 50 million environment steps with 10 new seeds, evaluate each run at 100 checkpoints spaced as in the tuning stage using 10{,}000 episodes per checkpoint, and report the highest expected return across checkpoints for each seed.

\paragraph{Computational resources}
Experiments are conducted across multiple GPU-equipped compute clusters using a range of NVIDIA accelerators, including V100, RTX 6000 Ada, A100, and H100 GPUs, totaling approximately \valuetotalgputext{} GPU-hours. Further details, such as compute time for hyperparameter search and all evaluation runs, are reported in Appendix~\ref{app:experimental_protocol_details}.
\begin{table}[!b]
  \caption{Normalized expected return ($\Delta \bar{R}^\pi_0\%$) with 95\% confidence intervals (CI) for each algorithm and environment, reporting the highest value achieved across training seeds and evaluation checkpoints. In each environment, the policy with the highest expected return is highlighted in bold, apart from the post-training variant $\text{VDN}_\text{BA}$$^*$. Policies whose 95\% CI overlaps with that of the best-performing policy are underlined. $\text{H}_\text{PS}$ is the baseline (0\%). $\text{VDN}_{\text{BA}}$$^*$: VDN with post-training budget-aware action selection (Section~\ref{subsec:open_challenge}).}
  \label{tab:best_model_returns}
  \centering
  \small
  \setlength{\tabcolsep}{4pt}
  \renewcommand{\arraystretch}{1.08}
  \resizebox{\ifdim\width>\textwidth\textwidth\else\width\fi}{!}{%
  \begin{tabular}{@{}clcccccc@{}}
    \toprule
    \thead{\textbf{Map}} & \thead{\textbf{Environment}} & \thead{\textbf{$\text{H}_\text{PS}$}} & \thead{\textbf{$\text{VDN}_{\text{BA}}$$^*$}} & \thead{\textbf{VDN}} & \thead{\textbf{QMIX}} & \thead{\textbf{MAPPO}} & \thead{\textbf{IPPO}} \\
    \midrule
    \multirow{4}{*}{{\shortstack[c]{\textbf{ToyExample}}}}
    & Constrained & 0.00\% & +16.39\% & \underline{+14.34\%} & \textbf{+14.68\%} & \underline{+14.31\%} & +11.91\% \\
    & {\footnotesize $\text{H}_\text{PS}$: $-473.98\text{M}$} & {[-0.60\,, 0.65]} & {[15.81\,, 16.89]} & {[13.75\,, 14.87]} & {[14.06\,, 15.22]} & {[13.70\,, 14.83]} & {[11.34\,, 12.52]} \\
    \addlinespace[2pt]
    \cmidrule(lr){2-8}
    \addlinespace[2pt]
    & Unconstrained & 0.00\% & -- & \underline{+2.45\%} & \textbf{+2.90\%} & \underline{+2.35\%} & +1.73\% \\
    & {\footnotesize $\text{H}_\text{PS}$: $-137.06\text{M}$} & {[-0.40\,, 0.37]} & -- & {[2.09\,, 2.76]} & {[2.56\,, 3.21]} & {[1.92\,, 2.75]} & {[1.33\,, 2.15]} \\
    \addlinespace[2pt]
    \midrule
    \addlinespace[2pt]
    \multirow{8}{*}{{\shortstack[c]{\textbf{Cologne}}}}
    & Critical (150M) & 0.00\% & +14.31\% & \textbf{+13.07\%} & +12.40\% & +10.66\% & -5.78\% \\
    & {\footnotesize $\text{H}_\text{PS}$: $-17.03\text{B}$} & {[-0.27\,, 0.26]} & {[14.07\,, 14.54]} & {[12.82\,, 13.31]} & {[12.18\,, 12.64]} & {[10.43\,, 10.91]} & {[-6.05\,, -5.54]} \\
    \addlinespace[2pt]
    \cmidrule(lr){2-8}
    \addlinespace[2pt]
    & Limited (200M) & 0.00\% & +18.81\% & \underline{+17.10\%} & \textbf{+17.25\%} & +12.29\% & +2.84\% \\
    & {\footnotesize $\text{H}_\text{PS}$: $-12.53\text{B}$} & {[-0.34\,, 0.33]} & {[18.47\,, 19.18]} & {[16.75\,, 17.45]} & {[16.90\,, 17.58]} & {[11.97\,, 12.63]} & {[2.48\,, 3.22]} \\
    \addlinespace[2pt]
    \cmidrule(lr){2-8}
    \addlinespace[2pt]
    & Moderate (300M) & 0.00\% & +24.07\% & +21.80\% & \underline{+22.38\%} & \textbf{+22.63\%} & +21.06\% \\
    & {\footnotesize $\text{H}_\text{PS}$: $-5.78\text{B}$} & {[-0.57\,, 0.61]} & {[23.75\,, 24.38]} & {[21.46\,, 22.15]} & {[22.02\,, 22.71]} & {[22.29\,, 22.97]} & {[20.73\,, 21.41]} \\
    \addlinespace[2pt]
    \cmidrule(lr){2-8}
    \addlinespace[2pt]
    & Unconstrained & 0.00\% & -- & -0.55\% & \textbf{+0.62\%} & \underline{+0.53\%} & \underline{+0.28\%} \\
    & {\footnotesize $\text{H}_\text{PS}$: $-3.85\text{B}$} & {[-0.20\,, 0.21]} & -- & {[-0.77\,, -0.36]} & {[0.43\,, 0.81]} & {[0.31\,, 0.77]} & {[0.03\,, 0.54]} \\
    \addlinespace[2pt]
    \midrule
    \addlinespace[2pt]
    \multirow{4}{*}{{\shortstack[c]{\textbf{CologneBonn-} \\ \textbf{Dusseldorf}}}}
    & Constrained & 0.00\% & +22.64\% & +20.40\% & \textbf{+24.11\%} & +11.67\% & +5.01\% \\
    & {\footnotesize $\text{H}_\text{PS}$: $-43.81\text{B}$} & {[-0.26\,, 0.28]} & {[22.37\,, 22.89]} & {[20.10\,, 20.65]} & {[23.83\,, 24.36]} & {[11.30\,, 11.97]} & {[4.67\,, 5.35]} \\
    \addlinespace[2pt]
    \cmidrule(lr){2-8}
    \addlinespace[2pt]
    & Unconstrained & \textbf{0.00\%} & -- & -5.69\% & \underline{-0.07\%} & -1.39\% & -1.38\% \\
    & {\footnotesize $\text{H}_\text{PS}$: $-14.67\text{B}$} & {[-0.15\,, 0.16]} & -- & {[-5.85\,, -5.54]} & {[-0.21\,, 0.06]} & {[-1.56\,, -1.21]} & {[-1.56\,, -1.20]} \\
    \bottomrule
  \end{tabular}
  }
\end{table}

\section{Results and discussion}
\label{sec:results}

\begin{wrapfigure}[17]{r}{0.46\linewidth}
    \centering
    \vspace{-3em}
    \includegraphics[]{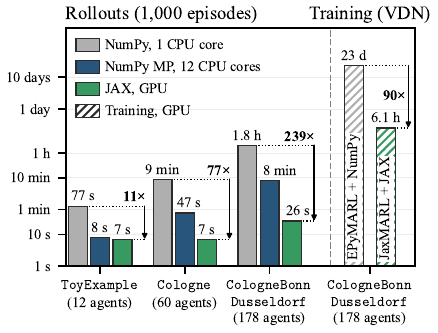}
    \vspace{-1.2em}
    \caption{Wall-clock time (log scale) of rollouts comparing NumPy on an AMD EPYC 7642 CPU and JAX on an NVIDIA GeForce RTX 4090 GPU. Arrows indicate JAX speedups over single-core NumPy. Training: VDN implementations in JaxMARL and EPyMARL on the same GPU.}
    \label{fig:jax_speedup}
\end{wrapfigure}
We evaluate the MARL algorithms VDN, QMIX, MAPPO, and IPPO on three IMP-act environments of increasing scale: \texttt{ToyExample} (12 agents), \texttt{Cologne} (60 agents), and \texttt{CologneBonnDusseldorf} (178 agents). For each environment, we consider both constrained and unconstrained budget configurations (Section~\ref{sec:experimental_protocol}).
The computational feasibility of the conducted experiments relies on the efficiency of our JAX implementation (Figure~\ref{fig:jax_speedup}). Relative to generating rollouts with single-core NumPy, GPU-accelerated JAX achieves speedups ranging from approximately $11\times$ in \texttt{ToyExample} to $239\times$ in \texttt{CologneBonnDusseldorf}, whereas NumPy multiprocessing on 12 cores achieves $10\times$ to $13\times$.
The computational gains extend to end-to-end training.
For instance, training VDN on \texttt{CologneBonnDusseldorf} with JaxMARL yields approximately \valuespeedup{}$\times$ speedup relative to EPyMARL, reducing the estimated training time from 23 days to 6 hours for 58.75 million environment steps (Appendix~\ref{app:compute_details}).

\begin{figure}[!t]
    \centering
    \includegraphics[]{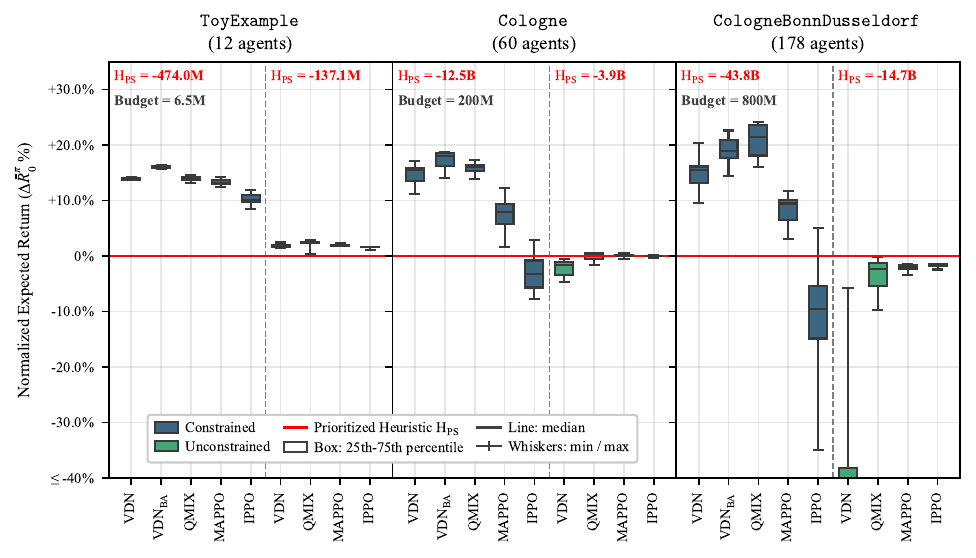}
    \caption{Normalized expected return, $\Delta \bar{R}^{\pi}_0 \%$, achieved by MARL algorithms relative to the baseline heuristic policy, $\hps$. Boxplots represent the highest expected return for each of the 10 executed training seeds. $\text{VDN}_{\text{BA}}$: VDN with post-training budget-aware action selection (Section~\ref{subsec:open_challenge}). The vertical axis is truncated at $-40\%$ for readability. The corresponding training curves are provided in Appendix \ref{app:additional_results}.}
    \label{fig:average_returns_boxplot}
    \vspace{-1em}
\end{figure}

\begin{figure}[h]
    \centering
    \includegraphics[]{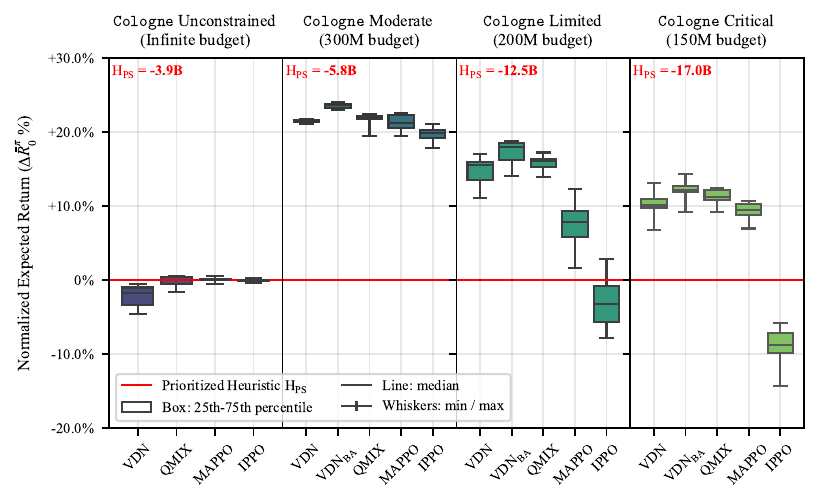}
    \caption{Normalized expected return, $\Delta \bar{R}^{\pi}_0 \%$, across 10 training seeds in the Cologne environment under multiple global budget constraints (Unconstrained, Moderate, Limited, and Critical). Expected returns are normalized with respect to the baseline heuristic policy $\hps$.}    \label{fig:average_returns_budget_comparison_boxplot}
\end{figure}

In Figures~\ref{fig:average_returns_boxplot} and \ref{fig:average_returns_budget_comparison_boxplot} in conjunction with Table~\ref{tab:best_model_returns}, we report the normalized expected return $\Delta\bar{R}^{\pi}_{0}$ (Equation~\ref{eq:normalized_return}) for each algorithm and environment, relative to the heuristic baseline $\hps$, with positive values indicating higher expected returns than the heuristic baseline.
VDN and QMIX outperform the heuristic baseline in all finite-budget environments, achieving improvements in normalized expected return of $+14.3\%$ and $+14.7\%$ in \texttt{ToyExample} and $+17.1\%$ and $+17.3\%$ in \texttt{Cologne} (limited budget configuration), and with QMIX achieving up to $+24.1\%$ in \texttt{CologneBonnDusseldorf}.
The additive reward model associated with inspection and repair actions may favor value decomposition methods, such as VDN and QMIX.
By expressing the joint action-value function in terms of individual action-value functions, these methods impose restrictions that may facilitate credit assignment across agents.
While VDN assumes an additive decomposition, QMIX allows more expressive value functions through mixing, which may be beneficial in settings with complex interactions among agents.
VDN and QMIX achieve comparable expected returns in the finite-budget \texttt{ToyExample} and \texttt{Cologne} environments, whereas QMIX outperforms VDN in the finite-budget 178-agent \texttt{CologneBonnDusseldorf} environment.
Its monotonic mixing network may capture non-additive interactions among heterogeneous segments, such as those induced by traffic rerouting and the shared budget.
In \texttt{ToyExample}, MARL algorithms outperform the heuristic baseline with relatively low variability across training runs. Variability across training runs increases in larger environments, reaching its highest levels in \texttt{CologneBonnDusseldorf}.


The contrast between unconstrained and constrained configurations reflects differences in baseline effectiveness and multi-agent learning complexity.
Without a global budget, road segments can be maintained without agents coordinating over a shared resource.
In this setting, $\hps$ conducts annual high-fidelity inspections and applies minor repairs whenever an inspection indicates fair or worse condition (Table~\ref{tab:heuristic_parameters}).
Forced replacements and severe traffic delays are rare under this policy, suggesting that \(\hps\) already provides an effective maintenance strategy.
As network scale increases to 178 agents, credit assignment from a global reward becomes more challenging, consistent with scalability limitations reported in prior benchmarks \citep{leroy2023imp}.
The lower expected return of VDN in unconstrained \texttt{CologneBonnDusseldorf} can be attributed to slower convergence under the hyperparameters transferred from constrained \texttt{Cologne}. Alternative top-ranked configurations with a smaller hidden layer and higher learning rate reach median normalized expected returns of $-4.3\%$ to $-1.8\%$, and doubling training to $100$ million environment steps raises the median from $-67.8\%$ to $-6.7\%$ (details in Appendix~\ref{app:vdn_hyperparameter_sensitivity}).
Under finite budget configurations, shared resource constraints and traffic rerouting induce system-level effects that static thresholds and fixed prioritization heuristic rules cannot easily accommodate. In contrast, MARL policies achieve substantial gains by conditioning actions on damage beliefs, segment features, and remaining budget.

In unconstrained \texttt{Cologne}, MAPPO and IPPO yield expected returns comparable to QMIX and outperform VDN.
They also achieve expected returns comparable to those of VDN and QMIX in \texttt{ToyExample}, but their performance deteriorates under budget constraints in larger environments.
This pattern may reflect the difficulty of multi-agent credit assignment under a shared budget.
As explained previously, VDN's additive decomposition may facilitate credit assignment.
MAPPO does not impose a value decomposition, but its centralized critic can exploit global information, potentially explaining its higher expected returns compared to IPPO, whose independent agents are more susceptible to non-stationarity \citep{Matignon2012IndependentRL}.
To further examine the effect of global budget constraints, we evaluate all algorithms in \texttt{Cologne} under four budget configurations: unconstrained, moderate (300M), limited (200M), and critical (150M) (Figure~\ref{fig:average_returns_budget_comparison_boxplot}). Under the moderate budget, VDN, QMIX, MAPPO, and IPPO achieve their largest median improvements in expected return relative to the baseline.
Lower global budgets increase the likelihood that proposed agent actions are replaced by routine inspections, requiring agents to prioritize maintenance actions on the most important segments.
In configurations under finite budget constraints, VDN and QMIX consistently outperform the heuristic baseline.
MAPPO also outperforms the baseline in all runs under the limited and critical budgets, with lower median expected returns than QMIX.
In contrast, IPPO generally yields lower expected returns than the baseline.
Under stricter budgets, the relative performance gains of MARL policies over $\hps$ narrow, although absolute expected-return improvements for VDN and QMIX increase compared to the moderate configuration (Table~\ref{tab:best_model_returns}).
As resource scarcity intensifies, unavoidable forced replacements elevate baseline costs while contracting the feasible preventive-maintenance policy space.
Concurrently, more frequent budget overruns increase the random replacement of proposed actions with routine inspections, introducing execution stochasticity that undermines coordination and learning stability, particularly for on-policy methods such as IPPO and MAPPO.

\arxivneedspace{12\baselineskip}
\subsection{Open challenges}
\label{subsec:open_challenge}
\begin{wrapfigure}{r}{0.39\linewidth}
    \centering
    \vspace{-1.6em}
    \includegraphics[]{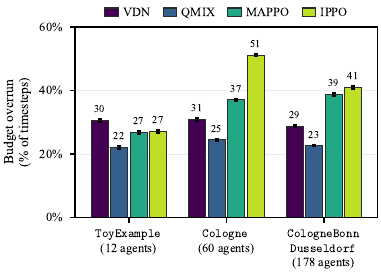}
    \captionsetup{skip=3pt}
    \caption{Percentage of timesteps in which the highest-return policies propose over-budget joint actions (1{,}000 episodes).}
    \label{fig:budget_overrun}
    \vspace{-0.9em}
\end{wrapfigure}
Although most MARL algorithms outperform the heuristic baseline, their learned policies frequently propose joint actions that exceed the global budget constraint (Figure~\ref{fig:budget_overrun}).
For example, the VDN policy with the highest expected return in \texttt{Cologne} exceeds the available budget in 31\% of timesteps on average.
In these cases, a random subset of the proposed actions is replaced with routine inspections (Section~\ref{sec:imp_act_env}).
This indicates that the agents do not consistently coordinate their actions within the budget limit, potentially compromising the allocation of resources across maintenance interventions.
To investigate the effect of this limitation, we introduce a budget-aware mechanism for VDN's decentralized action selection, named $\text{VDN}_{\text{BA}}$, which prioritizes actions by their Q-value-to-cost ratios when the proposed joint action exceeds the budget (details in Appendix~\ref{app:algorithms}).
In limited budget environments, $\text{VDN}_{\text{BA}}$ increases the highest expected returns obtained with VDN by 2.07\%--2.81\% of its magnitude (Figure~\ref{fig:average_returns_boxplot} and Table~\ref{tab:best_model_returns}). These improvements suggest that more effective coordination under shared global budget constraints could further increase expected returns.
However, $\text{VDN}_{\text{BA}}$ only modifies action selection when the budget constraint is violated, without explicitly optimizing resource allocation over time or accounting for non-linear interactions in network-wide traffic delays.
Learning policies that jointly address these challenges efficiently remains an open research problem.

Beyond policy performance, computational efficiency is critical for scaling MARL to larger infrastructure networks.
Despite the acceleration provided by our JAX implementation, training on larger maps remains computationally demanding.
For instance, a QMIX training run on \texttt{France} (734 agents) is estimated to require approximately 9 days.
Environments with more than 1{,}000 agents may also exceed GPU memory capacity for some algorithms due to the storage requirements of replay buffers or centralized critics.
Long training times also limit hyperparameter tuning on large environments, potentially requiring hyperparameters selected in smaller environments to be transferred with minimal adjustments.
Re-evaluating the top configurations from our hyperparameter search on the budget-constrained \texttt{Cologne} environment, we identify alternatives that improve VDN's expected returns in unconstrained \texttt{CologneBonnDusseldorf}, but yield lower expected returns under budget constraints (Figure~\ref{fig:vdn_hyperparameter_sensitivity}, Appendix~\ref{app:vdn_hyperparameter_sensitivity}).
While we retain the original hyperparameter configuration following our protocol, these results indicate that hyperparameters do not necessarily generalize across environments, highlighting the importance of robustness to hyperparameter selection.
\section{Conclusions}
Infrastructure management demands coordinated, long-horizon decision-making across large-scale, interdependent systems under global budget constraints.
To promote the development of scalable planning methods, we introduce IMP-act, a JAX-based suite of transportation network environments that incorporates stochastic deterioration, network-wide traffic dynamics, and global budget constraints.
Our JAX-based implementation achieves up to \valuespeedup$\times$ end-to-end training speedups over its NumPy/PyTorch counterpart, enabling systematic experimentation at scale.
Our experiments show that MARL algorithms generally outperform the expert-based heuristic baseline under finite budgets, where the shared budget must be allocated adaptively across heterogeneous road segments.
Without budget constraints, the gains of MARL over the heuristic baseline are considerably smaller, and in larger networks, MARL algorithms exhibit greater variability across training runs, highlighting the challenges of scaling MARL to large systems.
Moreover, the improvements obtained through budget-aware action selection reveal limitations in coordinating maintenance decisions across agents under shared budget constraints.
Future research could address these challenges through approaches such as inter-agent communication, graph neural networks, and hierarchical reinforcement learning.

\subsubsection*{Acknowledgments}
The authors gratefully acknowledge the computational and data resources provided by the Leibniz Supercomputing Centre (www.lrz.de) and the DelftBlue supercomputer, operated by the \citetalias{DHPC2024}. The research presented is supported by the TUM Georg Nemetschek Institute Artificial Intelligence for the Built World.

\clearpage

\appendix
\etocsetlocaltop.toc{part}
\etocsettocstyle
    {\section*{Appendix}}
    {}
\etocsetnexttocdepth{subsection}
\localtableofcontents
\section{Public repository, licenses, and reproducibility instructions}
\label{app:public_repository_license_and_documentation}

The IMP-act codebase is publicly available under the Apache License 2.0 at \impactgithub, containing installation files, unit tests, and documentation.
To enable integration with widely used MARL ecosystems, we provide wrappers and scripts to connect IMP-act with JaxMARL \citep{flair2023jaxmarl} and EPyMARL \citep{papoudakis2020benchmarking}, at \impactjaxmarlgithub{} and \impactepymarlgithub.
The reported experiments correspond to simulations executed by integrating IMP-act with the state-of-the-art algorithms available in JaxMARL.
The results and model checkpoints for all conducted experiments are available on Zenodo under the CC BY 4.0 license via this  \href{\zenodolink}{link}.

\subsection{Instructions for reproducing experimental results}
Detailed instructions for reproducing the training and evaluation results, the hyperparameter tuning campaign, and the figures and tables of this paper are provided in \texttt{Reproducing\_Results.md} at \impactjaxmarlgithub.
We provide a short overview below to demonstrate the ease of reproducibility using our adapted JaxMARL implementation.

\textbf{Environment setup.}
The following commands clone the required repository, which includes IMP-act as a submodule, set up the virtual environment, and install the required dependencies, with uv\footnote{\url{https://docs.astral.sh/uv/}}.
For logging training, the library relies on Weights \& Biases (wandb) \citep{wandb}. You can log in to wandb using your private API key.

\begin{tcolorbox}[
    colback=white,
    colframe=blue,
    colbacktitle=blue!10,
    coltitle=black,
    fonttitle=\bfseries,
    title=Environment setup,
]
\begin{Verbatim}[commandchars=\\\{\},numbersep=8pt,xleftmargin=-6pt,fontsize=\footnotesize,breaklines=false]
\PYG{c+c1}{\PYGZsh{} 1. Clone the repository with IMP\PYGZhy{}act as a submodule}
git\PYG{+w}{ }clone\PYG{+w}{ }\PYGZhy{}\PYGZhy{}depth\PYG{+w}{ }\PYG{l+m}{1}\PYG{+w}{ }\PYGZhy{}\PYGZhy{}branch\PYG{+w}{ }submission\PYG{+w}{ }\PYGZhy{}\PYGZhy{}recurse\PYGZhy{}submodules\PYG{+w}{ }\PYGZhy{}\PYGZhy{}shallow\PYGZhy{}submodules\PYG{+w}{ }\PYG{l+s+se}{\PYGZbs{}}
\PYG{+w}{  }https://github.com/AI\PYGZhy{}for\PYGZhy{}Infrastructure\PYGZhy{}Management/imp\PYGZhy{}act\PYGZhy{}JaxMARL.git
\PYG{n+nb}{cd}\PYG{+w}{ }imp\PYGZhy{}act\PYGZhy{}JaxMARL

\PYG{c+c1}{\PYGZsh{} 2. Install the dependencies with uv}
\PYG{c+c1}{\PYGZsh{}\PYGZsh{} Option A: CPU installation}
uv\PYG{+w}{ }sync\PYG{+w}{ }\PYGZhy{}\PYGZhy{}all\PYGZhy{}extras
\PYG{c+c1}{\PYGZsh{}\PYGZsh{} Option B: GPU installation (Linux, requires CUDA \PYGZgt{}= 12.8)}
uv\PYG{+w}{ }sync\PYG{+w}{ }\PYGZhy{}\PYGZhy{}all\PYGZhy{}extras\PYG{+w}{ }\PYGZhy{}\PYGZhy{}group\PYG{+w}{ }cuda

\PYG{n+nb}{source}\PYG{+w}{ }.venv/bin/activate
python\PYG{+w}{ }\PYGZhy{}c\PYG{+w}{ }\PYG{l+s+s2}{\PYGZdq{}import jax; print(jax.devices())\PYGZdq{}}\PYG{+w}{ }\PYG{c+c1}{\PYGZsh{} GPU: [cuda(id=0)]}

\PYG{c+c1}{\PYGZsh{} 3. (optional) Test installation}
python\PYG{+w}{ }experiments/example\PYGZus{}mpe.py\PYG{+w}{ }\PYG{c+c1}{\PYGZsh{} verifies JaxMARL installation}
python\PYG{+w}{ }experiments/example\PYGZus{}road\PYGZus{}env.py\PYG{+w}{ }\PYG{c+c1}{\PYGZsh{} verifies imp\PYGZhy{}act + JaxMARL installation}

\PYG{c+c1}{\PYGZsh{} 4. Set up Weights \PYGZam{} Biases for logging}
wandb\PYG{+w}{ }login
\PYG{c+c1}{\PYGZsh{} \PYGZlt{}enter wandb API key\PYGZgt{}}
\end{Verbatim}
\end{tcolorbox}

Alternatively, to simplify setup and ensure consistency across systems, we provide a Dockerfile that builds an image with all dependencies pre-installed. This is compatible with Linux and Windows (via WSL2). macOS users with Apple Silicon may require additional configuration (e.g., using Docker VMM or QEMU) due to AVX compatibility constraints.

\begin{tcolorbox}[
    colback=white,
    colframe=orange,
    colbacktitle=orange!10,
    coltitle=black,
    fonttitle=\bfseries,
    title=Alternative: Docker-based environment setup (Linux or Windows with WSL2)
]
\begin{Verbatim}[commandchars=\\\{\},numbersep=8pt,xleftmargin=-6pt,fontsize=\footnotesize,breaklines=false]
\PYG{c+c1}{\PYGZsh{} 1. Build the image of the submission branch from GitHub}
docker\PYG{+w}{ }buildx\PYG{+w}{ }build\PYG{+w}{ }\PYGZhy{}\PYGZhy{}platform\PYG{o}{=}linux/amd64\PYG{+w}{ }\PYGZhy{}t\PYG{+w}{ }imp\PYGZhy{}act\PYGZhy{}jaxmarl:submission\PYG{+w}{ }\PYGZhy{}\PYGZhy{}load\PYG{+w}{ }\PYG{l+s+se}{\PYGZbs{}}
\PYG{+w}{  }\PYG{l+s+s2}{\PYGZdq{}https://github.com/AI\PYGZhy{}for\PYGZhy{}Infrastructure\PYGZhy{}Management/imp\PYGZhy{}act\PYGZhy{}JaxMARL.git\PYGZsh{}submission\PYGZdq{}}

\PYG{c+c1}{\PYGZsh{} 2. Run the container (without a GPU, replace \PYGZhy{}\PYGZhy{}gpus all by \PYGZhy{}e JAX\PYGZus{}PLATFORMS=cpu)}
docker\PYG{+w}{ }run\PYG{+w}{ }\PYGZhy{}it\PYG{+w}{ }\PYGZhy{}\PYGZhy{}rm\PYG{+w}{ }\PYGZhy{}\PYGZhy{}gpus\PYG{+w}{ }all\PYG{+w}{ }imp\PYGZhy{}act\PYGZhy{}jaxmarl:submission\PYG{+w}{ }bash

\PYG{c+c1}{\PYGZsh{} 3. Set up Weights \PYGZam{} Biases for logging}
wandb\PYG{+w}{ }login
\PYG{c+c1}{\PYGZsh{} \PYGZlt{}enter wandb API key\PYGZgt{}}
\end{Verbatim}
\end{tcolorbox}

\textbf{Training agents.} Any reported training run can be reproduced by specifying the algorithm \texttt{\{ALG\}} (\texttt{vdn}, \texttt{qmix}, \texttt{mappo} or \texttt{ippo}), the environment configuration \texttt{\{ENV\}} (e.g., \texttt{ToyExample-v2}, \texttt{Cologne-v1-critical-budget} or \texttt{CologneBonnDusseldorf-v1-unconstrained}), and the seed \texttt{\{SEED\}} (200--209), as shown below.
\begin{tcolorbox}[
    colback=white,
    colframe=blue,
    colbacktitle=blue!10,
    coltitle=black,
    fonttitle=\bfseries,
    title=Training agents]
\begin{Verbatim}[commandchars=\\\{\},numbersep=8pt,xleftmargin=-6pt,fontsize=\footnotesize,breaklines=false]
\PYG{c+c1}{\PYGZsh{} Train an agent with fixed hyperparameters and seeds}
python\PYG{+w}{ }experiments/\PYG{o}{\PYGZob{}}ALG\PYG{o}{\PYGZcb{}}\PYGZus{}rnn\PYGZus{}road\PYGZus{}env.py\PYG{+w}{ }\PYGZhy{}\PYGZhy{}config\PYGZhy{}path\PYG{+w}{ }config/final\PYGZus{}runs\PYG{+w}{ }\PYG{l+s+se}{\PYGZbs{}}
\PYG{+w}{  }\PYGZhy{}\PYGZhy{}config\PYGZhy{}name\PYG{+w}{ }\PYG{o}{\PYGZob{}}ALG\PYG{o}{\PYGZcb{}}\PYGZus{}rnn\PYGZus{}road\PYGZus{}env\PYG{+w}{ }ENV\PYGZus{}KWARGS.map\PYGZus{}name\PYG{o}{=}\PYG{o}{\PYGZob{}}ENV\PYG{o}{\PYGZcb{}}\PYG{+w}{ }\PYG{n+nv}{SEED}\PYG{o}{=}\PYG{o}{\PYGZob{}}SEED\PYG{o}{\PYGZcb{}}

\PYG{c+c1}{\PYGZsh{} Example: algorithm = VDN, environment = ToyExample, seed = 200}
python\PYG{+w}{ }experiments/vdn\PYGZus{}rnn\PYGZus{}road\PYGZus{}env.py\PYG{+w}{ }\PYGZhy{}\PYGZhy{}config\PYGZhy{}path\PYG{+w}{ }config/final\PYGZus{}runs\PYG{+w}{ }\PYG{l+s+se}{\PYGZbs{}}
\PYG{+w}{  }\PYGZhy{}\PYGZhy{}config\PYGZhy{}name\PYG{+w}{ }vdn\PYGZus{}rnn\PYGZus{}road\PYGZus{}env\PYG{+w}{ }ENV\PYGZus{}KWARGS.map\PYGZus{}name\PYG{o}{=}ToyExample\PYGZhy{}v2\PYG{+w}{ }\PYG{n+nv}{SEED}\PYG{o}{=}\PYG{l+m}{200}
\end{Verbatim}
\end{tcolorbox}

\textbf{Checkpoint evaluation.} Download pretrained checkpoints and run evaluation scripts to replicate the performance reported in the paper. The best checkpoint of each training run is released on Zenodo, ranked by the performance of its seed, and a VDN checkpoint is evaluated with budget-aware action selection ($\text{VDN}_{\text{BA}}$) by \texttt{evaluation/vdn\_ba\_rnn\_road\_env.py}.

\begin{tcolorbox}[
    colback=white,
    colframe=blue,
    colbacktitle=blue!10,
    coltitle=black,
    fonttitle=\bfseries,
    title=Evaluate checkpointed models]
\begin{Verbatim}[commandchars=\\\{\},numbersep=8pt,xleftmargin=-6pt,fontsize=\footnotesize,breaklines=false]
\PYG{c+c1}{\PYGZsh{} Download the best checkpoint (rank 1) of an algorithm and environment}
\PYG{c+c1}{\PYGZsh{} and print the command that evaluates it on 1,000 episodes}
python\PYG{+w}{ }results/download.py\PYG{+w}{ }checkpoint\PYG{+w}{ }\PYG{o}{\PYGZob{}}ENV\PYG{o}{\PYGZcb{}}\PYG{+w}{ }\PYG{o}{\PYGZob{}}ALG\PYG{o}{\PYGZcb{}}\PYGZus{}rnn\PYG{+w}{ }\PYGZhy{}\PYGZhy{}rank\PYG{+w}{ }\PYG{l+m}{1}

\PYG{c+c1}{\PYGZsh{} Example: algorithm = VDN, environment = Cologne}
python\PYG{+w}{ }results/download.py\PYG{+w}{ }checkpoint\PYG{+w}{ }Cologne\PYGZhy{}v1\PYG{+w}{ }vdn\PYGZus{}rnn\PYG{+w}{ }\PYGZhy{}\PYGZhy{}rank\PYG{+w}{ }\PYG{l+m}{1}
python\PYG{+w}{ }evaluation/vdn\PYGZus{}rnn\PYGZus{}road\PYGZus{}env.py\PYG{+w}{ }\PYG{l+s+se}{\PYGZbs{}}
\PYG{+w}{  }\PYG{n+nv}{CHECKPOINT\PYGZus{}PATH}\PYG{o}{=}results/data/checkpoints/Cologne\PYGZhy{}v1\PYGZus{}\PYGZus{}vdn\PYGZus{}rnn\PYGZus{}\PYGZus{}rank01\PYGZus{}\PYGZus{}seed200\PYGZus{}\PYGZus{}step21662\PYG{+w}{ }\PYG{l+s+se}{\PYGZbs{}}
\PYG{+w}{  }\PYG{n+nv}{STEP}\PYG{o}{=}\PYG{l+m}{21662}\PYG{+w}{ }\PYG{n+nv}{TEST\PYGZus{}NUM\PYGZus{}ENVS}\PYG{o}{=}\PYG{l+m}{1000}

\PYG{c+c1}{\PYGZsh{} Mean return and 95\PYGZpc{} bootstrap confidence interval of every checkpoint}
\PYG{c+c1}{\PYGZsh{} of the training runs below \PYGZob{}RUNS\PYGZus{}PATH\PYGZcb{}}
python\PYG{+w}{ }evaluation/compute\PYGZus{}eval\PYGZus{}statistics.py\PYG{+w}{ }\PYG{o}{\PYGZob{}}RUNS\PYGZus{}PATH\PYG{o}{\PYGZcb{}}\PYG{+w}{ }\PYGZhy{}o\PYG{+w}{ }\PYG{o}{\PYGZob{}}OUTPUT\PYGZus{}PATH\PYG{o}{\PYGZcb{}}
\end{Verbatim}
\end{tcolorbox}

\textbf{Hyperparameter search.} The hyperparameter search samples random combinations from the search space of each algorithm and writes one training configuration per combination and seed, which is then trained like any other run.
\begin{tcolorbox}[
    colback=white,
    colframe=blue,
    colbacktitle=blue!10,
    coltitle=black,
    fonttitle=\bfseries,
    title=Hyperparameter search]
\begin{Verbatim}[commandchars=\\\{\},numbersep=8pt,xleftmargin=-6pt,fontsize=\footnotesize,breaklines=false]
\PYG{c+c1}{\PYGZsh{} Sample 50 combinations from the search space of an algorithm}
python\PYG{+w}{ }experiments/generate\PYGZus{}hyperparameter\PYGZus{}search\PYGZus{}configs\PYGZus{}random.py\PYG{+w}{ }\PYG{l+s+se}{\PYGZbs{}}
\PYG{+w}{  }experiments/config/hyper\PYGZus{}parameter\PYGZus{}tuning/cologne\PYGZus{}v1/\PYG{o}{\PYGZob{}}ALG\PYG{o}{\PYGZcb{}}\PYGZus{}sweep.yaml\PYG{+w}{ }\PYG{l+s+se}{\PYGZbs{}}
\PYG{+w}{  }\PYGZhy{}\PYGZhy{}num\PYGZhy{}samples\PYG{+w}{ }\PYG{l+m}{50}

\PYG{c+c1}{\PYGZsh{} Train one sampled run, e.g., VDN combination C0007 with seed 101}
python\PYG{+w}{ }experiments/vdn\PYGZus{}rnn\PYGZus{}road\PYGZus{}env.py\PYG{+w}{ }\PYG{l+s+se}{\PYGZbs{}}
\PYG{+w}{  }\PYGZhy{}\PYGZhy{}config\PYGZhy{}path\PYG{+w}{ }config/hyper\PYGZus{}parameter\PYGZus{}tuning/cologne\PYGZus{}v1/vdn\PYG{+w}{ }\PYG{l+s+se}{\PYGZbs{}}
\PYG{+w}{  }\PYGZhy{}\PYGZhy{}config\PYGZhy{}name\PYG{+w}{ }C0007\PYGZus{}seed101

\PYG{c+c1}{\PYGZsh{} Training commands of the tuning runs reported in this paper}
python\PYG{+w}{ }results/tuning\PYGZus{}commands.py
\end{Verbatim}
\end{tcolorbox}

\textbf{Figures and tables.} The figures and tables of this paper are created from the released results, which are downloaded from Zenodo when missing (except Figure 12, which requires policy rollouts).
\begin{tcolorbox}[
    colback=white,
    colframe=blue,
    colbacktitle=blue!10,
    coltitle=black,
    fonttitle=\bfseries,
    title=Figures and tables]
\begin{Verbatim}[commandchars=\\\{\},numbersep=8pt,xleftmargin=-6pt,fontsize=\footnotesize,breaklines=false]
python\PYG{+w}{ }results/create\PYGZus{}figures.py\PYG{+w}{ }\PYGZhy{}\PYGZhy{}skip\PYGZhy{}figure\PYGZhy{}12\PYG{+w}{ }\PYG{c+c1}{\PYGZsh{} figures (PDF) in results/figures/}
python\PYG{+w}{ }results/create\PYGZus{}tables.py\PYG{+w}{ }\PYG{c+c1}{\PYGZsh{} LaTeX tables in results/tables/}
\end{Verbatim}
\end{tcolorbox}

\subsection{Licenses}
IMP-act is released under the Apache 2.0 license. The model checkpoints and configuration files are publicly available on Zenodo under the CC BY 4.0 license. In addition to our implementation, we make use of the following resources:
\begin{itemize}[leftmargin=*]
\item \textbf{JaxMARL:} We adapt JaxMARL, which is originally released under the Apache 2.0 license, and document the modifications made to the original codebase.
\item \textbf{EPyMARL:} We provide a modified version of EPyMARL, originally released under the Apache 2.0 license, which includes additional wrappers and scripts. All modifications are documented, along with proper acknowledgment of the original license.
\item \textbf{Transportation network topologies and traffic data:} The environments are modeled using data from a publicly available dataset \citep{speth_synthetic_2022}, which is released under the CC BY 4.0 license.
\end{itemize}

\section{Background and algorithms}

We begin by providing a theoretical overview of the mathematical formulation of the sequential decision-making problem within the decentralized partially observable Markov decision process (Dec-POMDP) framework. In addition, we present a high-level conceptual overview of the algorithms used to optimize the inspection and maintenance policy in the developed road network environments, including both MARL methods and expert-based heuristic baselines.

\subsection{Dec-POMDP}
The infrastructure management decision problem for the road environments introduced here can be naturally formulated as a Dec-POMDP, a generalization of POMDP to multiple agents, which enables the optimization of cooperative multi-agent systems operating under uncertainty \citep{oliehoek2016concise,rashid2018qmix}. A Dec-POMDP is defined by the tuple
\(
\langle S,\, U,\, P,\, r,\, Z,\, O,\, n,\, \gamma \rangle
\).
The elements of this tuple are defined as follows:
\begin{itemize}
\item \(S\): the set of environment states, with \(s \in S\) denoting the true (but unobserved) state at each time step.
\item \(U\): the set of individual agent actions; each agent \(a \in A := \{1,\dots,n\}\) selects an action \(u^a \in U\), yielding the joint action \(\boldsymbol{u} = (u^1, \dots, u^n) \in U^n\).
\item \(P(s' \mid s, \boldsymbol{u}) : S \times U^n \times S \to [0,1]\): the transition function, specifying the probability of reaching state \(s'\) given the current state \(s\) and joint action \(\boldsymbol{u}\).
\item \(r(s, \boldsymbol{u}) : S \times U^n \to \mathbb{R}\): the global reward function, common to all agents.
\item \(Z\): the set of possible observations available to the agents.
\item \(O(s, \boldsymbol{u}, z^a): S \times U^n \times Z \to [0,1]\): the observation function, which specifies the probability that agent $a$ receives an observation \(z^a \in Z\) given the state \(s\) and the joint action \(\boldsymbol{u}\).
\item \(n\): the number of agents in the system.
\item \(\gamma \in [0,1)\): the discount factor that controls the decay of future rewards.
\end{itemize}

Each agent \(a \in A\) does not observe the true state, \(s_t\), but instead receives a local observation \(z^a_t \in Z\). To act under partial observability, each agent maintains an individual action–observation history
\(
\tau^a_t=(z^a_0,u^a_0,z^a_1,\dots,u^a_{t-1},z^a_t)\in \mathcal{T}:= (Z \times U)^* \times Z
\),
which summarizes the sequence of its past observations and actions up to time \(t\). The agent conditions its behavior on this history through a policy \(\pi^a(u^a_t \mid \tau^a_t): \mathcal{T} \times U \to [0,1]\). The set of all individual policies defines the joint policy \(\pi = (\pi^1, \dots, \pi^n)\). Under a joint policy \(\pi\), the system evolves as a stochastic process over states, observations, and actions. In this cooperative setting, the goal is to learn a joint policy that maximizes the expected long-term return.
Formally, the optimization problem is:
\begin{equation}
\pi^* = \underset{\pi}{\arg\max}~\mathbb{E}_{s_0 \sim p(s_0),\; s_{1:\infty},\, \mathbf{z}_{0:\infty},\, \boldsymbol{u}_{0:\infty
}} \left[ \sum_{t=0}^{\infty} \gamma^t r(s_t, \boldsymbol{u}_t) \right],
\end{equation}
where \(p(s_0)\) denotes the initial state distribution of the environment. The action–value function under the joint policy \(\pi\) is defined over the joint action–observation history \(\boldsymbol{\tau}_t := (\tau^1_t, \ldots, \tau^n_t)\) as:
\begin{equation}
Q^{\pi}(\boldsymbol{\tau}_t, \boldsymbol{u}_t)
= \mathbb{E}_{s_{t:\infty},\,\mathbf{z}_{t+1:\infty},\,\boldsymbol{u}_{t+1:\infty}} \left[ \sum_{i=0}^\infty \gamma^i r(s_{t+i}, \boldsymbol{u}_{t+i}) \,\middle|\, \boldsymbol{\tau}_t, \boldsymbol{u}_t \right],
\end{equation}
where the expectation is taken over future trajectories induced by the policy \(\pi\) and the (unknown) environment dynamics. Similarly, the value function is defined as:
\begin{equation}
V^{\pi}(\boldsymbol{\tau}_t) = \mathbb{E}_{s_{t:\infty},\,\mathbf{z}_{t+1:\infty},\,\boldsymbol{u}_{t:\infty}} \left[ \sum_{i=0}^\infty \gamma^i r(s_{t+i}, \boldsymbol{u}_{t+i}) \,\middle|\, \boldsymbol{\tau}_t \right].
\end{equation}

\subsection{Algorithms}
\label{app:algorithms}
In this section, we describe the algorithms used for learning policies within the Dec-POMDP framework. These algorithms differ in how they approach policy learning, either through direct policy parameterization (policy-based methods) or value function approximation (value-based methods). For example, policy-based methods such as IPPO and MAPPO rely on actor-critic architectures to directly learn stochastic policies, while value-based methods such as VDN and QMIX focus on estimating action-value functions, often leveraging value decomposition to enable scalability in multi-agent settings. We begin with independent learning methods that involve no explicit coordination among agents, and progressively transition to algorithms based on centralized training with decentralized execution (CTDE), and value function factorization. In all algorithms, we leveraged parameter sharing among agents with recurrent neural network (RNN) policies to encode action-observation histories. Readers are referred to the original papers for further details. A comprehensive review of cooperative multi-agent reinforcement learning algorithms can also be found in \citep{albrecht2024marl, amato2024first}.

\paragraph{Proximal policy optimization (PPO) \citep{schulman2017proximal}} An actor-critic policy gradient method originally designed for \textit{single-agent} reinforcement learning. PPO builds on the stability of trust-region methods while offering a simpler and more practical implementation. Formally, PPO constrains the magnitude of policy updates by clipping the change in action probabilities between the new and old policies during training. Specifically, PPO optimizes the clipped surrogate objective:
\begin{equation}
\mathcal{L}^{\text{CLIP}}(\theta) = \mathbb{E}_t \left[ \min \left( \rho_t(\theta) \hat{\mathcal{A}}_t,\ \text{clip}(\rho_t(\theta), 1 - \epsilon,\ 1 + \epsilon) \hat{\mathcal{A}}_t \right) \right],
\end{equation}
where \({ \rho_t}(\theta) = \frac{\pi_\theta(u_t \mid \tau_t)}{\pi_{\theta_{\text{old}}}(u_t \mid \tau_t)} \) is the probability ratio between the new and old policies, and \( \hat{\mathcal{A}}_t = \sum_{l=0}^{t_{h} - t - 1} (\gamma \lambda)^l \delta_{t+l} \) is the advantage estimate computed using generalized advantage estimation (GAE), with temporal difference (TD) error \( \delta_t = r_t + \gamma V^{\pi}(\tau_{t+1}) - V^{\pi}(\tau_t) \). Here, \( \lambda \in [0,1] \) controls the bias-variance trade-off.

\subsubsection{IPPO}
Independent proximal policy optimization (IPPO) \citep{wittIndependentLearningAll2020} extends PPO to multi-agent reinforcement learning by learning a decentralized policy \( \pi^a \) for each agent \( a \). Each policy is trained independently using its own local observations and shared rewards, with its own critic to estimate an individual advantage function. The PPO-clipped objective is applied separately to each agent's trajectory, enabling stable, but decentralized policy updates without imposing explicit inter-agent coordination. Hence, IPPO optimizes the following surrogate objective:
\begin{equation}
\mathcal{L}^a_{\mathrm{IPPO}}(\theta^a)
= \mathbb{E}_t\left[
  \min\Bigl(
    \rho^a_{t}(\theta^a)\,\hat{\mathcal{A}}_{t}^{a},\
    \mathrm{clip}\bigl(\rho^a_{t}(\theta^a),\,1-\epsilon,\,1+\epsilon\bigr)\,\hat{\mathcal{A}}_{t}^{a}
  \Bigr)
\right],
\end{equation}
where \( \rho_t^a(\theta^a) = \frac{\pi_{\theta^a}(u_t^a \mid \tau_t^a)}{\pi_{\theta_{\text{old}}^a}(u_t^a \mid \tau_t^a)} \) is the probability ratio between the current and previous policies for agent \( a \), and \( \hat{\mathcal{A}}_t^a \) is the local advantage estimate computed using GAE. Note that although IPPO does not impose explicit coordination mechanisms, the agents share the same environment dynamics, which can trigger emergent cooperation during training.

\subsubsection{MAPPO}
Multi-agent proximal policy optimization (MAPPO) \citep{yu2021surprising} is an extension of PPO to multi-agent reinforcement learning that adopts a CTDE paradigm to facilitate agent coordination. Specifically, MAPPO uses a centralized critic that has access to the global state of the environment, and all agents' local observations. As a result, agents share a common advantage estimate derived from the centralized value function. In addition, MAPPO typically shares policy parameters across agents, which is particularly efficient when agents have identical observation and action spaces.

MAPPO optimizes the clipped surrogate objective for each agent \( a \) using a centralized advantage estimate \( \hat{\mathcal{A}}_t \) shared across agents:
\begin{equation}
\mathcal{L}_{\text{MAPPO}}^a(\theta) = \mathbb{E}_t \left[ \min \left( \rho^{a}_{t}(\theta) \hat{\mathcal{A}}_t,\ \text{clip}(\rho^{a}_{t}(\theta), 1 - \epsilon,\ 1 + \epsilon) \hat{\mathcal{A}}_t \right) \right].
\end{equation}

\subsubsection{VDN}
Belonging to the family of value-based algorithms, which optimize the policy by learning the action-value function, VDN \citep{sunehag2018value} decomposes the joint action-value function by assuming it can be expressed as a sum of the individual agents' value functions. Each local value function is conditioned on the agent's own action-observation history \( \tau^{a}_{t} \):
\begin{equation}
Q^{\text{tot}}(\boldsymbol{\tau}_t, \boldsymbol{u}_t) = \sum_{a=1}^n Q^a(\tau_t^a, u_t^a) \, ,
\end{equation}
where \( Q^{\text{tot}} \) is the joint action-value function, \( \boldsymbol{\tau}_t = (\tau_t^1, \dots, \tau_t^n) \) represents the joint histories of all agents, and \( Q^a(\tau_t^a, u_t^a) \) is the local action-value function of agent \( a \).

Similar to MAPPO, VDN follows the centralized training and decentralized execution (CTDE) paradigm. During training, each agent learns its own local Q-function using a shared, centralized reward signal. However, during execution, agents act greedily based on their individual Q-functions. In VDN, this setup allows agents to learn independently while still jointly optimizing a shared objective, since they all receive the same reward during training. Specifically, agents are trained to minimize a temporal-difference loss based on the sum of their individual Q-functions:
\begin{equation}
\mathcal{L}_{\text{VDN}} = \mathbb{E}_{\boldsymbol{\tau}_t, \boldsymbol{u}_t, r_t, \boldsymbol{\tau}_{t+1}} \left[ \left( r_t + \gamma \max_{\boldsymbol{u}_{t+1}} \sum_{a=1}^n Q^{a, \text{target}}(\tau_{t+1}^a, u_{t+1}^a) - \sum_{a=1}^n Q^a(\tau_t^a, u_t^a) \right)^2 \right],
\end{equation}
where \( Q^{a,\text{target}} \) denotes the target Q-network for agent \( a \), which is a periodically updated copy of the online Q-network used to enable stable bootstrapping.

\subsubsection{Budget-aware VDN policy}
\label{subsec:vdn_ba}
This section details additional performance gains achieved using a modified, budget-aware (BA) VDN policy, \(\text{VDN}_{\text{BA}}\), which prioritizes high-importance actions when the proposed joint action exceeds the remaining budget, allowing them to take precedence over lower-priority ones. Specifically, this is achieved via the actions' advantage over the \texttt{routine inspection} action, divided by the incremental cost of the action compared to \texttt{routine inspection}, $\xi(\tau_t^a,\phi)$:
\begin{equation}
    \xi(\tau_t^a,\phi)
    = \frac{\Delta Q^a(\tau_t^a, u_{\text{greedy}}^a ,\phi)}{-\Delta r^{\text{mnt}, a}(u_{\text{greedy}}^a)}
    = \frac{Q^a(\tau_t^a, u_{\text{greedy}}^a, \phi) - Q^a(\tau_t^a, u_{\text{ri}}^a, \phi)}{- \left(r^{\text{mnt}, a}(u_{\text{greedy}}^a) - r^{\text{mnt}, a}(u_{\text{ri}}^a)\right)} \, ,
\end{equation}
with:
\begin{equation*}
    u^a_{\text{greedy}} = \underset{u^a}{\arg \max }\ Q^a(\tau^{a}_{t}, u^{a}, \phi) \, ,
\end{equation*}
where $\phi$ are the learned VDN parameters, $u_{\text{ri}}$ is the \textit{routine inspection} action, and $r^{\text{mnt}, a}$ is the maintenance reward (i.e. negative maintenance cost) of segment $a$, so the denominator is the (positive) incremental cost of $u_{\text{greedy}}^a$ over routine inspection. Forced replacements are always admitted.
This selection process continues, admitting actions with the highest ratio $\xi(\tau_t^a,\phi)$, until the budget constraint is met, preempting the environment's random admission order (Section~\ref{sec:imp_act_env}). This is akin to the action prioritization used by the baseline heuristic (Appendix \ref{subsubsec:action_prioritization_heuristic}) with a dynamic segment prioritization based on the VDN Q-values and action costs.

\subsubsection{QMIX}
QMIX \citep{rashid2018qmix} introduces a distinct way of decomposing the joint action-value function that relaxes the summation assumption imposed by VDN. Instead of assuming additive factorization, QMIX enforces that the joint Q-function is a monotonic function of the agents' individual Q-functions. The key idea is to ensure that the global argmax over the joint action-value function remains consistent with the individual argmax operations performed locally by each agent. This monotonicity constraint is formalized as:
\begin{equation}
Q^{\text{tot}}(\boldsymbol{\tau}_t, \boldsymbol{u}_t) = f\left(Q^1(\tau_t^1, u_t^1), \dots, Q^n(\tau_t^n, u_t^n)\right), \quad \text{with} \quad \frac{\partial Q^{\text{tot}}}{\partial Q^a} \geq 0 \quad \forall a \, .
\end{equation}
Under this constraint, the joint greedy action can be obtained as a concatenation of local greedy actions derived from the agents' local Q-functions:
\begin{equation}
\arg\max_{\boldsymbol{u}_t} Q^{\text{tot}}(\boldsymbol{\tau}_t, \boldsymbol{u}_t) = \left( \arg\max_{u_t^1} Q^1(\tau_t^1, u_t^1),\ \dots,\ \arg\max_{u_t^n} Q^n(\tau_t^n, u_t^n) \right).
\end{equation}
To implement this factorization, QMIX employs a centralized mixing network that combines the individual Q-values through a monotonic function, with the network parameters conditioned on the global state. QMIX is trained to minimize the following TD loss:
\begin{equation}
\mathcal{L}_{\text{QMIX}} = \mathbb{E}_{\boldsymbol{\tau}_t, \boldsymbol{u}_t, r_t, s_t, s_{t+1}, \boldsymbol{\tau}_{t+1} } \left[ \left( r_t + \gamma \max_{\boldsymbol{u}_{t+1}} Q^{\text{tot}, \text{target}}(\boldsymbol{\tau}_{t+1}, \boldsymbol{u}_{t+1}, s_{t+1}) - Q^{\text{tot}}(\boldsymbol{\tau}_t, \boldsymbol{u}_t, s_t) \right)^2 \right],
\end{equation}
where \( Q^{\text{tot}} \) is the joint action-value function produced by the online mixing network conditioned on the global state \( s_t \), and \( Q^{\text{tot}, \text{target}} \) is the corresponding target network.

\subsection{Expert-based heuristic policies}
\label{app:heuristics}
This section defines the general form of a heuristic policy and presents three variants: uninformed heuristics, inspection-based heuristics, and action prioritization. Unless stated otherwise, all decision rules are assumed to apply uniformly across road segments.

A \emph{heuristic policy} is defined by a set of parameterized decision rules $\text{H}_{\mathbf{w}}$, with \(\mathbf{w}=(w_1, w_2, \dots, w_{|\mathbf{w}|})\).
Given a set of decision rules \(\mathbf{w}\), the objective is to identify the optimized heuristic policy (i.e., the heuristic policy that maximizes the expected return):
\begin{equation}
    \label{eq:optimal_heuristic_strategy}
    \mathbf{w}^*= \underset{\mathbf{w}}{\arg\max }~
    \mathbb{E}[R_0^{\text{H}_{\mathbf{w}}}].
\end{equation}

\subsubsection{Uninformed heuristics}
\label{subsubsec:naive_heuristics}
To establish baselines specific to IMP-act environments, we implement a set of uninformed heuristic policies that do not take into account information from the environment, including:
\begin{itemize}
    \item Always routine inspection: routine inspection actions are selected at every timestep for all road segments.
    \item Random actions: uniformly distributed random actions are selected at every timestep for all road segments.
    \item Always minor repair: minor repair actions are selected at every timestep for all road segments.
\end{itemize}

Additionally, we investigate more sophisticated expert-based heuristic policies, including threshold-based approaches, as adopted in the infrastructure management community \citep{de2020review, bismut2021optimal}. The thresholds are normally defined based on observed deterioration levels or estimated component/system failure probabilities \citep{straub2005risk}.
In the following subsections, we define thresholds for road segments based on inspection outcomes or estimated damage probabilities.

\subsubsection{Heuristics based on inspection outcomes}
\label{subsubsec:observation_based_heuristics}
In this case, the heuristic policy for a road segment at time step \(t\) is conditioned on the inspection outcome \( i_t \), which is simulated and provided by the environment.
It should be noted that inspection outcomes are noisy and do not exactly reflect the damage state.
In Appendix \ref{app:env_details}, we describe the considered inspection models.
Specifically, we define a heuristic rule in which a minor repair is executed if the received inspection outcome indicates a damage state at or below a threshold $i_\mathrm{thres}$, with damage states numbered from 5 (very good) to 1 (poor) as in Table~\ref{tab:states_iri}.
Additionally, we define a periodic inspection interval, \(T^{\mathrm{insp}}\), for selecting high-fidelity observations.
In summary, the heuristic is formulated as:
\begin{equation}
\label{eq:insp_based_minrep_insp_dn}
\text{H}_{(T^{\mathrm{insp}},\, i_{\mathrm{thres}})} =
\begin{cases}
    \text{minor repair}~(u_2), & \text{if } i_t \le i_{\mathrm{thres}},  \\
    \text{high-fidelity inspection}~(u_1), & \text{if } t \bmod T^{\mathrm{insp}} = 0, \\
    \text{routine inspection}~(u_0), & \text{otherwise} \, ,
\end{cases}
\end{equation}
where parameters, \(\bm{w}=(T^{\mathrm{insp}}, i_\mathrm{thres})\), can be found by applying Equation \ref{eq:optimal_heuristic_strategy}.
If several conditions hold at the same time step, the first listed one applies, so a minor repair takes precedence over a scheduled high-fidelity inspection.

\subsubsection{Action prioritization}
\label{subsubsec:action_prioritization_heuristic}
As described in Section \ref{sec:imp_act_env}, the set of chosen maintenance actions is only executed if their cost is within the remaining global budget. If the chosen actions exceed the remaining budget, the environment admits them in a random order and replaces the remainder by routine inspections (Section~\ref{sec:imp_act_env}). Since this randomized selection can be suboptimal, we want to formulate an action prioritization to improve the policy's performance. We refer to this policy as \(\text{H}_\text{PS}\). \( \text{VDN}_\text{BA} \) in Section \ref{subsec:vdn_ba} performs this action prioritization by using the individual action's Q-values provided by the learned action-value estimator. For the heuristics, such a value estimate is unavailable. Therefore, actions have to be ordered via a heuristic prioritization rule \( \xi \). The considered options are traffic volumes, segment lengths, and action costs, which can be sorted in increasing or decreasing order. The final prioritization order for each environment can be determined by simulating environment rollouts, applying sets of parameters, and choosing the one that maximizes the expected return \( \mathbb{E} [R_0^\pi]\).
\paragraph{Top-$k$ selection}
Building upon the definition of the prioritization rule $\xi$, we introduce a ranking-based selection mechanism to further optimize budget allocation over time. We define a subset of agents, $A_{\text{top-}k, t} \subseteq A$, consisting of the $k$ segments with the highest priority values according to $\xi$ at timestep $t$. The heuristic policy is then modified to restrict action selection for lower-priority segments. Specifically, for any agent $a \notin A_{\text{top-}k, t}$, the decision rule is overridden to force the selection of the \textit{routine inspection} action $u_0$, preventing the consumption of resources by non-critical segments.

This selection is designed to reserve the budget for high-priority maintenance tasks throughout the budget cycle. However, to prevent unspent budget from expiring unused at the end of the cycle, this restriction is lifted during the final decision timestep of the budget cycle $B$. If $(t + 1) \bmod B  = 0$, the Top-$k$ selection is deactivated, allowing all agents to request maintenance actions subject only to the standard global budget validation described previously.
\section{IMP-act environment details}
\label{app:env_details}

\subsection{Deterioration modeling}
\label{App:deter_model}
\begin{wraptable}{r}{0.40\textwidth}
\vspace{-1.2em}
\centering
\captionsetup{justification=centering}
\caption{Road segment damage states based on IRI values.}
\label{tab:states_iri}
\small
\begin{tabular}{@{}ccc@{}}
\toprule
\makecell{Damage\\state \((d)\)} & Condition & \makecell{IRI\\(m/km)} \\ \midrule
5                  & Very Good                        & \textless 0.95      \\
4                  & Good                             & 0.95 – 1.56         \\
3                  & Fair                             & 1.57 – 2.19         \\
2                  & Mediocre                         & 2.20 – 3.14         \\
1                  & Poor                             & \textgreater 3.15   \\ \bottomrule
\end{tabular}
\vspace{-0.5em}
\end{wraptable}
We define pavement-condition states for each road segment using the International Roughness Index (IRI), which is computed from measured longitudinal profiles via the simulated vertical-displacement response of a quarter-car model. The IRI (m/km) values are then discretized into five condition states, following \citet{saifullah2024multi}, as listed in Table \ref{tab:states_iri}.

As detailed in Section \ref{sec:imp_act_env}, each agent may select one of five actions:
\texttt{routine inspection}, \texttt{high-fidelity inspection}, \texttt{minor repair}, \texttt{major repair}, or \texttt{replacement}.
A minor repair comprises moderate patching (affecting <10\% of the surface area), surface treatments, partial-depth patching, or a thin asphalt-concrete overlay. Major repair includes extensive patching, full-depth patching, and structural overlays \citep{saifullah2024multi}.

Each action is associated with a specific transition-probability matrix, following transportation agencies' practices. Inspection actions account for the effect of non-stationary deterioration and update the probability distribution over possible damage states according to the defined inspection model.
The non-stationary deterioration model \(p(d_{t+1}|d_{t}, \alpha_{t}) \) captures the damage evolution as a function of the current deterioration rate \(\alpha_t\).
Based on the damage deterioration probabilities indicated in \citep{saifullah2024multi}, we fit the model linearly by considering that the damage deterioration rate increases over time.
The non-stationary transition model is stored in the \texttt{deterioration\_nonstationary.npz} file.
The deterioration rate \(\alpha\) includes 50 discrete states, one for each year, and transitions according to \(p(\alpha_{t+1}| \alpha_{t}) \) by one year every time step unless a replacement action is executed, in which case the deterioration rate is reset to its initial, intact value.
For further details on non-stationary deterioration modeling, the reader is directed to \citep{ papakonstantinou2014planning,morato2022optimal}.
With respect to maintenance actions, the transition models are shown in Tables \ref{tab:tr_minor}-\ref{tab:tr_replace}. Note that, following a minor repair, there remains a non-zero chance of transitioning to a worse state, reflecting the uncertainty associated with a failed repair.

\begin{table}[b]
    \centering
    \small
    \captionsetup{justification=centering}
    \setlength{\tabcolsep}{3pt}
    \begin{minipage}[t]{0.32\textwidth}
        \centering
        \caption{Damage transition probabilities, \(p(d_{t+1} \mid d_t, u_t = \texttt{minor repair})\).}
        \label{tab:tr_minor}
        \begin{tabular}{@{}c*{5}{>{\centering\arraybackslash}p{2.0em}}@{}}
        \toprule
        & \multicolumn{5}{c}{$d_{t+1}$} \\ \cmidrule(l){2-6}
        $d_t$ & 5 & 4 & 3 & 2 & 1 \\
        \midrule
        5 & 0.97 & 0.03 \\
        4 & 0.85 & 0.12 & 0.03 \\
        3 & 0.45 & 0.40 & 0.12 & 0.03 \\
        2 & & 0.45 & 0.40 & 0.12 & 0.03 \\
        1 & & & 0.45 & 0.40 & 0.15 \\
        \bottomrule
        \end{tabular}
    \end{minipage}\hfill
    \begin{minipage}[t]{0.32\textwidth}
        \centering
        \caption{Damage transition probabilities, \(p(d_{t+1} \mid d_t, u_t = \texttt{major repair})\).}
        \label{tab:tr_major}
        \begin{tabular}{@{}c*{5}{>{\centering\arraybackslash}p{2.0em}}@{}}
        \toprule
        & \multicolumn{5}{c}{$d_{t+1}$} \\ \cmidrule(l){2-6}
        $d_t$ & 5 & 4 & 3 & 2 & 1 \\
        \midrule
        5 & 1.00 \\
        4 & 0.95 & 0.05 \\
        3 & 0.80 & 0.20 \\
        2 & 0.70 & 0.25 & 0.05 \\
        1 & 0.45 & 0.35 & 0.20 \\
        \bottomrule
        \end{tabular}
    \end{minipage}\hfill
    \begin{minipage}[t]{0.32\textwidth}
        \centering
        \caption{Damage transition probabilities, \(p(d_{t+1} \mid d_t, u_t = \texttt{replacement})\).}
        \label{tab:tr_replace}
        \begin{tabular}{@{}c*{5}{>{\centering\arraybackslash}p{2.0em}}@{}}
        \toprule
        & \multicolumn{5}{c}{$d_{t+1}$} \\ \cmidrule(l){2-6}
        $d_t$ & 5 & 4 & 3 & 2 & 1 \\
        \midrule
        5 & 1.00 \\
        4 & 1.00 \\
        3 & 1.00 \\
        2 & 1.00 \\
        1 & 1.00 \\
        \bottomrule
        \end{tabular}
    \end{minipage}
\end{table}

We consider two types of inspection---a cheaper, low-fidelity routine inspection and a more expensive, high-fidelity inspection.
The inspection outcome probabilities, defined as a function of the damage state, are listed in Tables \ref{tab:low_fidelity_obs} and \ref{tab:high_fidelity_obs}.
A routine inspection is conducted by default unless a high-fidelity inspection or a replacement action is performed.
\begin{table}[tb]
    \centering
    \small
    \captionsetup{justification=centering}
    \begin{minipage}[t]{0.48\textwidth}
        \centering
        \caption{Inspection outcome probabilities, \(p(i_t \mid d_t, u_t = \texttt{routine inspection})\).}
        \label{tab:low_fidelity_obs}
        \begin{tabular}{@{}c*{5}{>{\centering\arraybackslash}p{2.8em}}@{}}
        \toprule
        & \multicolumn{5}{c}{$i_t$} \\ \cmidrule(l){2-6}
        $d_t$ & 5 & 4 & 3 & 2 & 1 \\
        \midrule
        5 & 0.80 & 0.20 \\
        4 & 0.20 & 0.60 & 0.20 \\
        3 & & 0.20 & 0.60 & 0.20 \\
        2 & & & 0.20 & 0.60 & 0.20 \\
        1 & & & & 0.20 & 0.80 \\
        \bottomrule
        \end{tabular}
    \end{minipage}\hfill
    \begin{minipage}[t]{0.48\textwidth}
        \centering
        \caption{Inspection outcome probabilities, \(p(i_t \mid d_t, u_t = \texttt{high-fidelity inspection})\).}
        \label{tab:high_fidelity_obs}
        \begin{tabular}{@{}c*{5}{>{\centering\arraybackslash}p{2.8em}}@{}}
        \toprule
        & \multicolumn{5}{c}{$i_t$} \\ \cmidrule(l){2-6}
        $d_t$ & 5 & 4 & 3 & 2 & 1 \\
        \midrule
        5 & 0.95 & 0.05 \\
        4 & 0.05 & 0.90 & 0.05 \\
        3 & & 0.05 & 0.90 & 0.05 \\
        2 & & & 0.05 & 0.90 & 0.05 \\
        1 & & & & & 1.00 \\
        \bottomrule
        \end{tabular}
    \end{minipage}
\end{table}

\begin{table}[tb]
    \caption{Costs (negative rewards) in monetary units incurred by inspection and maintenance actions per mile of road.}
    \centering
    \begin{tabular}{llllll}
    \toprule
        & $d = 5$ & $d = 4$  & $d = 3$   & $d = 2$  & $d = 1$   \\
        \midrule
        Routine inspection &	$3.000\cdot 10^3$ &	$3.000\cdot 10^3$&	$3.000\cdot 10^3$&	$3.000\cdot 10^3$&	$3.000\cdot 10^3$\\
        High-fidelity inspection & $1.000\cdot 10^4$ &	$1.000\cdot 10^4$&	$1.000\cdot 10^4$&	$1.000\cdot 10^4$&	$1.000\cdot 10^4$\\
        Minor repair&	$2.003\cdot 10^6$&	$2.003\cdot 10^6$&	$2.003\cdot 10^6$&	$2.003\cdot 10^6$&	$2.003\cdot 10^6$\\
        Major repair&	$7.503\cdot 10^6$&	$7.503\cdot 10^6$&	$7.503\cdot 10^6$&	$7.503\cdot 10^6$&	$7.503\cdot 10^6$\\
        Replacement&	$3.500\cdot 10^7$&	$3.500\cdot 10^7$&	$3.500\cdot 10^7$&	$3.500\cdot 10^7$&	$4.200\cdot 10^7$\\
    \bottomrule
    \end{tabular}
    \label{tab:cost_model}
    \vspace{1em}
    \caption{Terminal costs (negative rewards) in monetary units per mile of road.}
    \centering
    \begin{tabular}{llllll}
    \toprule
       Damage state & $d = 5$ & $d = 4$  & $d = 3$   & $d = 2$  & $d = 1$   \\
        \midrule
        Cost & $0.0$ &	$2.0\cdot 10^6$ &	$2.0\cdot 10^6$&	$7.5\cdot 10^6$&	$4.2\cdot 10^7$ \\
    \bottomrule
    \end{tabular}
    \label{tab:terminal_cost}
\end{table}

The costs of inspection and maintenance actions are described in Table \ref{tab:cost_model}.
For \texttt{high-fidelity inspection}, \texttt{minor repair}, and \texttt{major repair}, the costs are considered to be independent of the deterioration states.
As previously described, routine inspection is always performed, incurring an additional cost of 3,000 monetary units per mile except for \texttt{high-fidelity inspection} and \texttt{replacement} actions.
If an agent selects the \texttt{replacement} action while in damage states 5 to 2, it incurs a cost of \(3.5 \cdot 10^7\) monetary units per mile, whereas replacement in the worst condition (i.e., damage state 1) costs \(4.2\cdot 10^7\) monetary units per mile due to the severe deterioration of the road.
To encourage the preservation of road networks in good condition at the end of the 50-year horizon, we additionally incorporate terminal costs based on the damage state of each road segment at the final time step, as indicated in Equation \ref{eq:cum_disc_reward}.
The corresponding terminal costs are listed in Table \ref{tab:terminal_cost}.
We define the terminal costs based on the consideration that more severe damage states require more extensive maintenance actions.

\subsection{Traffic modeling}
\label{subsec:traffic_modeling}

In addition to maintenance and replacement costs, actions are also associated with travel delay due to reduced road capacity and travel speed. In this work, we assume that inspections do not affect the capacity and travel time. Minor repair, major repair, and replacement actions affect the capacity and/or the speed during the intervention period. The duration of this action, $D(u_{t}^a)$, depends on the type of action as detailed in Table~\ref{tab:time_capacity}.

\begin{table}[htbp!]
  \caption{Maintenance actions' durations, and the affected capacity and vehicle speed.}
  \label{tab:time_capacity}
  \centering
  \begin{tabular}{lrrr}
    \toprule
     Action ($u_{t}^a$) & $D(u_{t}^a)$ (days) & $f(u_{t}^a) = C_{e,t}^{\text{new}}/C_{e,t}^{\text{orig}}$ & $\nu_{e,t}^{\text{new}}$ (km/h)$^*$\\
    \midrule
    Routine inspection  &  0  & 1 & 100\\
    High-fidelity inspection &  0 & 1 & 100 \\
    Minor repair & 28.125 & 0.75 & 100 \\
    Major repair & 106.25 & 0.75 & 80 \\
    Replacement & 365 & 0.5 & 80 \\
    \bottomrule
    \multicolumn{3}{l}{$^*$Original speed $\nu_{e,t}^{\text{orig}} = 100$ km/h} \\
    \end{tabular}
\end{table}

The capacity of a segment $e$ at timestep $t$, denoted $C_{e,t}$, and its free-flow travel time, $t_{e,t}^0$, are updated based on the chosen maintenance action $u_{t}^a$. The original capacity of segment $e$ at timestep $t$ before any action at this timestep is $C_{e,t}^{\text{orig}}$, and the new capacity after action $u_{t}^a$ is $C_{e,t}^{\text{new}}(u_{t}^a) = f(u_{t}^a) \cdot C_{e,t}^{\text{orig}}$, where $f(u_{t}^a)$ is the capacity reduction factor for action $u_{t}^a$ from Table~\ref{tab:time_capacity}. Similarly, the new speed $\nu_{e,t}^{\text{new}}$ dictates the updated free-flow travel time $t_{e,t}^{0,\text{new}}(u_{t}^a)$, which is the free-flow travel time of segment $e$ at timestep $t$ when action $u_{t}^a$ is active. These updated characteristics influence the segment's Bureau-of-Public-Roads travel-time function $t_{e,t}(v_{e,t}) = t_{e,t}^{0,\text{new}}(u_{t}^a) + k_e v_{e,t}^{\beta}$, where $v_{e,t}$ is the traffic volume on segment $e$ at timestep $t$.

The capacities $C_{e,t}^{\text{new}}(u_{t}^a)$ and free-flow travel times $t_{e,t}^{0,\text{new}}(u_{t}^a)$ are updated according to the chosen action $u_{t}^a$ for each segment $e \in [1 \dots n]$ at timestep $t$, where $u_{t}^a$ is the action of agent $a=e$ that manages segment $e$. The total travel time across the network, given a vector of traffic volumes $\mathbf{v}_t = (v_{e,t})_{e \in [1 \dots n]}$, is $T_{\text{TA}}(\mathbf{v}_t) = \sum_{e \in [1 \dots n]} t_{e,t}(v_{e,t}) \cdot v_{e,t}$. The traffic assignment process yields the traffic volume vector $\mathbf{v}_t$ under these modified network conditions. This results in the worst-case total travel time, denoted $T_{\text{TA}}^{\text{wc}}(\mathbf{v}_t)$, calculated using the segment characteristics prevailing during the interventions.

This worst-case total travel time $T_{\text{TA}}^{\text{wc}}(\mathbf{v}_t)$ is then interpolated with the base total travel time $T_{\text{TA}}(\mathbf{v}^*)$ (i.e., travel time under no interventions, using $t_{e,t}^{0,\text{orig}}$ and $C_{e,t}^{\text{orig}}$ for all segments $e \in [1 \dots n]$ at timestep $t$) according to the maximum duration of any action undertaken in the current timestep. Let $D_{\text{max},t} = \max_{a \in A} \{D(u_{t}^a)\}$ be this maximum action duration at timestep $t$. The actual travel time experienced in the system, $T_{\text{TA}}(\mathbf{v}_t)$, which is used for calculating the delay component of the reward $r_t^{\text{delay}} = T_{\text{TA}}(\mathbf{v}^{\star}) - T_{\text{TA}}(\mathbf{v}_t)$, is determined by interpolating between the worst-case and base travel times. The precise interpolation mechanism scales the impact of the disruption:

\begin{equation}
    T_{\text{TA}}(\mathbf{v}_t) = \left( \frac{D_{\text{max},t}}{365} \right) T_{\text{TA}}^{\text{wc}}(\mathbf{v}_t) + \left( 1 - \frac{D_{\text{max},t}}{365} \right) T_{\text{TA}}(\mathbf{v}^*) \, .
\end{equation}

This formulation assumes that the disruption caused by maintenance actions affects the average travel time proportionally to the length of the longest maintenance activity within that year, as per Table~\ref{tab:time_capacity}.

\paragraph{Traffic assignment}
In order to approximately solve the traffic assignment problem for the given road network with given origin-destination pairs under the influence of the chosen maintenance actions, we employ the method of successive averages \citep{sheffi1985urban} to determine the traffic user equilibria. This requires the computation of the shortest paths for all origin-destination pairs, which we implement in JAX using the Floyd-Warshall algorithm \citep{floyd1962shortestpath}. In the following, we outline the traffic assignment algorithm implemented in JAX:

Let $k$ be the iteration counter, and $e$ denotes a link (road segment) in the network. $v_e^{base}$ is the fixed base traffic volume on link $e$, and $v_e^{assign,(k)}$ be the dynamically assigned volume (volume) on link $e$ at iteration $k$.
$v_e^{(k)} = v_e^{assign,(k)} + v_e^{base}$ is the total traffic volume on link $e$ at iteration $k$.
$t_e(v_e)$ is the travel time on link $e$ as a function of its total traffic volume $v_e$.
$g_{oo'}$ is the travel demand between origin $o$ and destination $o'$.
$y_e^{\text{assign},(k)}$ is the auxiliary assigned traffic volume on link $e$ at iteration $k$ (from All-or-Nothing assignment of $g_{oo'}$). $\omega$ is the update step size.

\begin{enumerate}
    \item Initialization (iteration $k=0$):
    \begin{itemize}
        \item The initial total flow on each link is $v_e^{(0)} = v_e^{base}$.
        \item Set the iteration counter $k \leftarrow 1$.
    \end{itemize}

    \item Travel time update (iteration $k$):
    \begin{itemize}
        \item Calculate link travel times $t_e^{(k-1)} = t_e(v_e^{(k-1)})$ based on the total flows of the previous iteration $v_e^{(k-1)}$ using the Bureau-of-Public-Roads travel-time function.
    \end{itemize}

    \item All-or-nothing assignment (iteration $k$):
    \begin{itemize}
        \item For each origin-destination (O-D) pair $(o,o')$, find the shortest path based on the current link travel times $t_e^{(k-1)}$.
        \item Assign the entire demand $g_{oo'}$ for each O-D pair to its respective shortest path.
        \item Sum these assigned demands on each link to obtain the auxiliary assigned link flows $y_e^{assign,(k)}$ over all origin-destination pairs.
        \[
        y_e^{\text{assign},(k)} = \sum_{o,o'} g_{oo'} \, \mathds{1}_e(o,o')
        \]
        where $\mathds{1}_e(o,o') = 1$ if link $e$ is on the shortest path between origin $o$ and destination $o'$, and $0$ otherwise.
    \end{itemize}

    \item Flow update (iteration $k$):
    \begin{itemize}
        \item Update the assigned link flows using a weighted average:
        \[
        v_e^{assign,(k)} = (1 - \omega) v_e^{assign,(k-1)} + \omega\ y_e^{assign,(k)}
        \]
    \end{itemize}

    \item Convergence check:
    \begin{itemize}
        \item Calculate the current total link flows: $v_e^{(k)} = v_e^{assign,(k)} + v_e^{base}$.
        \item Check if a convergence criterion is met.
        \begin{itemize}
            \item Maximum number of iterations reached.
            \item The change in assigned link flows between successive iterations is sufficiently small:
            \[
            \sum_e \bigl| v_e^{(k)} - v_e^{(k-1)}\bigr| < \epsilon_{\text{TA}}
            \]
        \end{itemize}
        \item If converged, stop. The final flows are $v_e = v_e^{(k)}$.
        \item Else, set $k \leftarrow k+1$ and go to Step 2.
    \end{itemize}
\end{enumerate}

\subsection{Reward model}
\label{app:reward_model}
At each decision step \(t\), the instantaneous reward is formulated as:
\(
r_t \;=\; r^{\text{mnt}}_t \;+\; \eta\, r^{\text{delay}}_t,
\)
where both terms are expressed as costs (i.e., negative rewards).
The maintenance term, \(r^{\text{mnt}}_t \le 0\), aggregates the costs of all maintenance actions executed at step~\(t\), including inspections, repairs, and replacements.
Costs are accumulated over all road segments.
The traffic term, \(r^{\text{delay}}_t \le 0\), is the negative increase in total travel time over the base travel time induced by the current network state and the executed actions.
Let \(\mathbf v^{\star}\) denote the baseline traffic volumes obtained under the unconstrained network.
The total travel time is denoted by \(T_{\text{TA}}(\mathbf v)\) and the traffic-delay component of the reward is defined as:
\(
r^{\text{delay}}_t
\;=\;
\left( T_{\text{TA}}(\mathbf v^{\star}) - T_{\text{TA}}(\mathbf v_t) \right)\,.
\)
This component is weighted by \(\eta > 0\) in the total reward.
At the terminal step \(t_h\), an additional term, \(r^{\text{term}}_{t_h}\), is applied based on the damage condition of all road segments.
This term penalizes poor final asset states and encourages policies that preserve infrastructure condition over the planning horizon.

The scalarization weight \(\eta\) balances maintenance against
traffic-delay costs.
Rather than fixing a global value, we compute a map-specific \(\eta\) so that both components have approximately equal magnitude on average.
For each map, we estimate \(\eta\) using one-step rollouts in an
unconstrained variant of the environment, temporarily setting
\(\eta \leftarrow 0\) to isolate the reward components, applying the following procedure:
\begin{enumerate}
    \item Instantiate the unconstrained environment for the map and set the
    travel-time weight to zero (\(\eta \leftarrow 0\)).
    \item For each road segment \(e \in \{1,\dots,n\}\), perform a single-step
    rollout in which a replacement action is applied to segment \(e\) while all other segments take the routine inspection action.
    \item Record from the environment:
    \begin{itemize}
        \item the resulting maintenance cost \(m_e\) (i.e., the maintenance
        reward component for that step), and
        \item the induced traffic delay \(T_e = T_{\text{TA}}(\mathbf v_e) - T_{\text{TA}}(\mathbf v^{\star})\),
        where \(\mathbf v_e\) denotes the traffic volumes after applying the
        action on segment \(e\).
    \end{itemize}
    \item Compute the empirical means \(\bar{m} = \frac{1}{n}\sum_{e=1}^n m_e\)
    and \(\bar{T} = \frac{1}{n}\sum_{e=1}^n T_e\).
    \item Set
    \begin{equation}
    \label{eq:eta_def}
    \eta \;=\; \left|\kappa\,\frac{\bar{m}}{\bar{T}}\right|,
    \end{equation}
    where \(\kappa = 1.25\) is a calibration factor used to balance the expected reward components under an optimized policy.
\end{enumerate}
This construction yields an approximate normalization.
For a typical corrective intervention, the maintenance and delay contributions have comparable magnitudes, preventing one component from dominating purely due to scale.

\subsection{IMP-act map configurations}
\label{app:imp_act_maps}
IMP-act provides default map configurations derived from a European road traffic dataset \citep{speth_synthetic_2022}, which integrates OpenStreetMap road geometries and demand patterns into simplified road networks suitable for large-scale simulation.
From this dataset, we curate country-level maps spanning Central, Western, Northern, Southern, and Eastern Europe, including dense metropolitan regions (e.g., Germany, France, the United Kingdom), medium-scale national networks (e.g., Austria, Sweden, Poland), and smaller or more fragmented networks (e.g., Luxembourg, Slovenia, Macedonia).
The maps (\texttt{Cologne} and \texttt{CologneBonnDusseldorf}) are derived from the same dataset \citep{speth_synthetic_2022}, and we additionally include the illustrative \texttt{ToyExample} map for introductory
experiments and testing.
Each map configuration defines a directed graph whose edges represent aggregated road segments.
Segment parameters encode baseline travel times and congestion
coefficients used in the Bureau-of-Public-Roads travel-time model, together with origin-destination demand required to solve the traffic-assignment problem.
Maintenance actions modify segment attributes and thereby affect both network capacity and resulting traffic flows.

IMP-act includes a total of 37 maps, which are diverse in both scale and structure.
As summarized in Table~\ref{tab:map_stats}, the maps range from a network with \(6\) nodes and \(12\) segments to national-scale graphs with more than 1,000 segments.
The demand level (i.e., number of trips) and planning budgets span multiple orders of magnitude, and the coefficient of variation of segment lengths varies substantially across maps, reflecting differences between relatively homogeneous toy instances and highly heterogeneous real-world
networks.
This heterogeneity induces distinct congestion regimes, redundancy levels, and coordination challenges, enabling evaluation across heterogeneous transport networks rather than tuning to a single instance.

\begin{table}[ht]
\centering
\caption{Diversity of the IMP-act maps. The 37 maps span orders-of-magnitude variation in network scale (nodes and road segments), demand intensity (trips), available planning resources (budgets), and geometric heterogeneity (segment-length coefficient of variation).}
\label{tab:map_stats}
\begin{tabular}{lcl}
\toprule
Attribute & Range / Count & Notes \\
\midrule
Total maps & 37 & All road networks derived from \citet{speth_synthetic_2022} \\
& & except \texttt{ToyExample} (synthetic, illustrative network) \\
\midrule
Nodes per map & 6 -- 419 & Directed graph nodes \\
Road segments per map & 12 -- 1,090 & Directed graph edges \\
Trips per map & 5 -- 41,650 & OD-demand scale \\
Budget per map (million units) & 6.5 -- 15,000 & Budget per five-year cycle \\
Segment-length CoV per map & 0.000 -- 2.811 & CoV: Std.\ deviation / mean of segment lengths \\
\bottomrule
\end{tabular}
\end{table}

\subsection{Global budget specification}
\label{app:budget_details}
Budget levels for the constrained environments are derived automatically from rollout statistics collected in the corresponding unconstrained environment.
The objective is to define representative budget constraints that reflect typical maintenance expenditure scales while remaining independent of MARL-based policies.
For a given map, we instantiate the unconstrained environment and execute a simple rule-based maintenance policy over multiple independent rollouts.
The policy periodically schedules inspections and prioritizes repairs based on observed damage thresholds, providing a stable and interpretable reference behavior.
In our default budget configurations, we run \(1{,}000\) rollouts with a horizon of
\(50\) decision steps and a maintenance aggregation period of \(5\) steps.
Per-step maintenance costs reported by the environment are recorded for each
rollout.

To obtain comparable budget units, step-wise maintenance costs are aggregated into disjoint maintenance periods of fixed length.
For each rollout, the total maintenance cost incurred within each period is calculated, resulting in a collection of per-period maintenance costs across rollouts and time windows.
Let \(\{r^{\text{mnt}}_j\}_{j=1}^{n_q}\) denote the empirical sample of per-period maintenance rewards obtained from all rollouts and periods.
Budget candidates are defined as selected quantiles of the corresponding cost distribution:
\begin{equation}
    \ \bar{c}_q = \mathrm{Quantile}_q(\{-r^{\text{mnt}}_j\}),
\label{eq:budgets_quantiles}
\end{equation}
where \(q \in (0,1)\) denotes the quantile level (e.g., \(q \in \{0.50,\,0.75,\,0.95\}\) in the default budget configurations).
Since maintenance costs are represented internally as negative rewards, the corresponding positive budget magnitudes are obtained by negating these values.
To improve numerical stability and interpretability, the resulting budgets are rounded to human-readable magnitudes.
Each selected quantile defines a distinct budget constraint (e.g., moderate,
limited, critical), enabling controlled variation of resource availability
while preserving consistency across maps.

\section{Computational aspects}
\label{app:compute_details}

This section details the methodology and findings regarding the computational speedups observed when utilizing JAX in comparison to NumPy for simulating IMP-act environments. The comparative analysis comprises the examination of two different aspects of computational speedup.

\subsection{Environment rollout efficiency comparison}

\begin{table}[ht]
  \caption{Speedup comparison for 1,000 episodes. Speedup for NumPy multi-processing (MP) and JAX is calculated relative to the respective environment's NumPy timing for 1,000 episodes, e.g., for JAX, Speedup = Time(NumPy) / Time(JAX).}
  \label{tab:speedup_comparison_environments}
  \centering
  \begin{tabular}{@{}l r rr rr@{}}
    \toprule
    \multirow{2}{*}{Environment} & NumPy & \multicolumn{2}{c}{NumPy (MP)} & \multicolumn{2}{c}{JAX} \\
    \cmidrule(lr){2-2} \cmidrule(lr){3-4} \cmidrule(lr){5-6}
     & \makecell[c]{Time (s)} & \makecell[c]{Time (s)} & \makecell[c]{Speedup} & \makecell[c]{Time (s)} & \makecell[c]{Speedup} \\
    \midrule
    \texttt{ToyExample} & 77.1 & 7.8 & 9.9 & 7.0 & 11.0 \\
    \texttt{Cologne} & 540.0 & 47.2 & 11.4 & 7.0 & 77.1 \\
    \texttt{CologneBonnDusseldorf} & 6301.3 & 481.8 & 13.1 & 26.4 & 238.7 \\
    \bottomrule
  \end{tabular}
\end{table}

In this comparison, we directly inspect the wall-clock time required to simulate the JAX and NumPy environments. The core metric for this comparison is the wall-clock time required to simulate a specified number of timesteps, evaluated under multiple configurations across the three IMP-act environments. It is acknowledged that direct comparisons between CPU-based NumPy and GPU-accelerated JAX executions are influenced by the underlying hardware. Furthermore, JAX's just-in-time (JIT) compilation introduces an initial overhead during the first execution, followed by significantly accelerated subsequent calls. The use of JAX-specific optimizations such as \texttt{vmap} and \texttt{scan}, as well as the degree of parallelism employed in NumPy environments (e.g., number of CPU cores), are also considered as factors influencing execution times. Table~\ref{tab:speedup_comparison_environments} presents the resulting speedups of using multiprocessing for NumPy and the JAX-based rollout method, compared to the base NumPy implementation for 1{,}000 episodes (50,000 timesteps). All experiments were conducted on a dual-socket AMD EPYC 7642 system with 12 CPU cores allocated and an NVIDIA GeForce RTX 4090 GPU with 24 GB of VRAM.

\subsection{Efficiency of the end-to-end JAX environment--JaxMARL training pipeline}
\begin{table}[t]
\centering
\caption{End-to-end VDN training performance on \texttt{CologneBonnDusseldorf} (178 agents), comparing an integrated JAX--JaxMARL pipeline with a NumPy--EPyMARL baseline. For the baseline, throughput is measured over a 24\,h run and used to extrapolate the time to 58{,}752{,}000 environment steps.}
\label{tab:vdn_performance_comparison}
\resizebox{\linewidth}{!}{%
\begin{tabular}{lccccc}
\toprule
\textbf{Pipeline} &
\makecell{Environment\\steps} &
\makecell{Wall-clock\\time} &
\makecell{Throughput\\(steps/s)} &
\makecell{Time for\\58{,}752{,}000 steps} &
\makecell{Speedup\\($\times$)} \\
\midrule
JAX / JaxMARL
& 58{,}752{,}000
& 21{,}952 s ($\approx$ 6.1 h)
& \textbf{2{,}676}
& \textbf{21{,}952 s ($\approx$ 6.1 h)}
& \textbf{\valuespeedup.53} \\
NumPy / EPyMARL
& 2{,}510{,}400
& 84{,}919 s ($\approx$ 23.6 h)
& 29.56
& 1{,}987{,}397 s ($\approx$ 23 days)
& 1 \\
\bottomrule
\label{tab:vdn end-to-end performance}
\end{tabular}%
}
\end{table}
We evaluate the performance of the end-to-end training pipeline by comparing our integrated JAX environment--JaxMARL training pipeline with the NumPy environment--EPyMARL training pipeline on the \texttt{CologneBonnDusseldorf} environment (178 agents) using the VDN algorithm.
Hyperparameters across both pipelines are matched as closely as possible to ensure a fair comparison.
Performance is assessed in terms of wall-clock time required to complete a VDN training regimen reaching 58.75~million environment steps.
Because the full training is prohibitively time-consuming in the NumPy--EPyMARL pipeline, this baseline is executed for a fixed duration of 24 hours, and the total time required to reach the target number of environment steps is extrapolated from the observed throughput.
As reported in Table~\ref{tab:vdn end-to-end performance}, the JAX-based pipeline achieves an approximately $\valuespeedup\times$ higher throughput than the NumPy--EPyMARL implementation for this end-to-end VDN training workload.

The substantial reduction in computation time afforded by the JAX ecosystem facilitates more extensive experimentation and iteration than is practical with traditional NumPy-based approaches for problems of this complexity.
\section{Experimental protocol details}
\label{app:experimental_protocol_details}

\subsection{Hyperparameters and tuning}
We tune and evaluate all algorithms with a common protocol: (i) pilot runs, (ii) hyperparameter tuning, and (iii) evaluation runs, each described below. For each algorithm, the pilot configuration, the tuning search space, and the selected final configuration are reported in Table~\ref{tab:vdn_hypers} (VDN), Table~\ref{tab:qmix_hypers} (QMIX), Table~\ref{tab:mappo_hypers} (MAPPO), and Table~\ref{tab:ippo_hypers} (IPPO). Table~\ref{tab:compute_accounting} summarizes the GPU hours spent in each stage.

In the \texttt{CologneBonnDusseldorf} environment, which includes 178 agents, GPU memory becomes a critical bottleneck, highlighting the limitations of current MARL algorithms. It restricts the replay buffer size of VDN and QMIX, and caps the number of parallel environments of MAPPO and IPPO.
While longer rollouts can compensate for fewer environments by collecting more data per environment, this proportionally increases training time.

\paragraph{Pilot runs.}
To characterize the learning behaviour of the algorithms and to set the training budgets for tuning and evaluation, we first run each algorithm on \texttt{ToyExample}, \texttt{Cologne}, and \texttt{CologneBonnDusseldorf}. Each algorithm uses a representative configuration  chosen based on prior experiments on similar environments. We train for a large budget of \(N_{\text{timesteps}}^{\text{pilot}} = 50 \times 10^6\) environment time steps to assess convergence, with \(N_{\text{seeds}}^{\text{pilot}} = 3\) random seeds per algorithm and map. Performance is evaluated at \(N_{\text{ckpt.}} = 100\) approximately equally spaced checkpoints, using \(N_{\text{eval}} = 1{,}000\) evaluation episodes per checkpoint. Because trajectory collection varies across algorithms, checkpoints cannot always be placed exactly at the nominal interval of \(N_{\text{timesteps}}^{\text{pilot}} / N_{\text{ckpt.}}\) time steps, so we evaluate at the nearest feasible time step.

\paragraph{Hyperparameter tuning.}
Based on the pilot runs, algorithms without a replay buffer (MAPPO and IPPO) are trained for \(N_{\text{timesteps}} = 50 \times 10^6\) environment time steps, and those with one (VDN and QMIX) for \(20 \times 10^6\), as replay-based methods reuse previously collected transitions. Adjusting budgets for such differences in sample utilization follows prior benchmarking practice~\citep{papoudakis2020benchmarking}. Each algorithm has a discrete search space of 64 to 192 configurations, with ranges informed by the respective algorithm papers and previous benchmarks \citep{papoudakis2020benchmarking,flair2023jaxmarl}. As an exhaustive grid search is infeasible, we randomly sample 50 configurations per algorithm and evaluate each on \texttt{Cologne}, which is representative of the benchmark suite in terms of network characteristics and computational complexity. Every configuration is run with the same \(N_{\text{seeds}}^{\text{tune}} = 3\) random seeds and evaluated as in the pilot runs. We select the configuration with the highest evaluation return, taking the best checkpoint of each run and averaging over the three seeds, and use it in all subsequent experiments.

\paragraph{Evaluation runs.}
For each algorithm and map, we train the selected configuration for \(N_{\text{timesteps}} = 50 \times 10^6\) environment time steps with \(N_{\text{seeds}}^{\text{eval}} = 10\) new random seeds. Performance is measured as in the pilot runs, except that each checkpoint is evaluated on \(N_{\text{eval}} = 10{,}000\) episodes.

\begin{table}[!b]
\centering
\caption{VDN hyperparameters: pilot runs, hyperparameter tuning search space (on \texttt{Cologne}), and selected final-run configuration.}
\label{tab:vdn_hypers}
\footnotesize
\begin{tabular}{@{}llll@{}}
\toprule
Hyperparameter & Pilot & Search space & Selected \\
\midrule
TOTAL\_TIMESTEPS & $50 \times 10^{6}$ & $20 \times 10^{6}$ & $50 \times 10^{6}$ \\
NUM\_ENVS & 16 & 32 & 32 \\
NUM\_STEPS & 128 & 51 & 51 \\
BUFFER\_SIZE & $5 \times 10^{3}$ & $5 \times 10^{3}$ & $5 \times 10^{3}$ \\
BUFFER\_BATCH\_SIZE & 32 & 32 & 32 \\
HIDDEN\_SIZE & 512 & [128, 512] & 512 \\
EPS\_START & 1 & 1 & 1 \\
EPS\_FINISH & 0.05 & [0, 0.05] & 0 \\
EPS\_DECAY (env. steps) & $5 \times 10^{6}$ & $\left[ 2 \times 10^{6},\ 4 \times 10^{6} \right]$ & $4 \times 10^{6}$ \\
MAX\_GRAD\_NORM & 10 & 10 & 10 \\
TARGET\_UPDATE\_INTERVAL & 10 & [10, 200] & 10 \\
TAU & 1 & 1 & 1 \\
NUM\_EPOCHS & 8 & 8 & 8 \\
LR & $5 \times 10^{-5}$ & $\left[ 1 \times 10^{-3},\ 5 \times 10^{-4},\ 1 \times 10^{-4},\ 5 \times 10^{-5} \right]$ & $1 \times 10^{-4}$ \\
LEARNING\_STARTS & $1 \times 10^{4}$ & $1 \times 10^{4}$ & $1 \times 10^{4}$ \\
LR\_LINEAR\_DECAY & False & False & False \\
GAMMA & 0.99 & 0.99 & 0.99 \\
ENV\_KWARGS &  &  &  \\
\quad encoding\_type & none & none & none \\
\quad include\_extra\_observations &  &  &  \\
\qquad segment\_lengths & True & True & True \\
\qquad volumes & True & True & True \\
\qquad capacity & False & False & False \\
REW\_SCALE & $1 \times 10^{-9}$ & $1 \times 10^{-9}$ & $1 \times 10^{-9}$ \\
\bottomrule
\end{tabular}
\end{table}

\begin{table}[H]
\centering
\caption{QMIX hyperparameters: pilot runs, hyperparameter tuning search space (on \texttt{Cologne}), and selected final-run configuration.}
\label{tab:qmix_hypers}
\footnotesize
\begin{tabular}{@{}llll@{}}
\toprule
Hyperparameter & Pilot & Search space & Selected \\
\midrule
TOTAL\_TIMESTEPS & $50 \times 10^{6}$ & $20 \times 10^{6}$ & $50 \times 10^{6}$ \\
NUM\_ENVS & 16 & 32 & 32 \\
NUM\_STEPS & 128 & 51 & 51 \\
BUFFER\_SIZE & $5 \times 10^{3}$ & $5 \times 10^{3}$ & $5 \times 10^{3}$ \\
BUFFER\_BATCH\_SIZE & 32 & 32 & 32 \\
HIDDEN\_SIZE & 512 & [128, 512] & 128 \\
EPS\_START & 1 & 1 & 1 \\
EPS\_FINISH & 0.05 & [0, 0.05] & 0 \\
EPS\_DECAY (env. steps) & $5 \times 10^{6}$ & $\left[ 2 \times 10^{6},\ 4 \times 10^{6} \right]$ & $2 \times 10^{6}$ \\
MAX\_GRAD\_NORM & 10 & 10 & 10 \\
TARGET\_UPDATE\_INTERVAL & 10 & [10, 200] & 200 \\
TAU & 1 & 1 & 1 \\
NUM\_EPOCHS & 8 & 8 & 8 \\
LR & $5 \times 10^{-5}$ & $\left[ 1 \times 10^{-3},\ 5 \times 10^{-4},\ 1 \times 10^{-4},\ 5 \times 10^{-5} \right]$ & $1 \times 10^{-3}$ \\
LEARNING\_STARTS & $1 \times 10^{4}$ & $1 \times 10^{4}$ & $1 \times 10^{4}$ \\
LR\_LINEAR\_DECAY & False & False & False \\
GAMMA & 0.99 & 0.99 & 0.99 \\
MIXER\_EMBEDDING\_DIM & 64 & [32, 64] & 32 \\
MIXER\_HYPERNET\_HIDDEN\_DIM & 256 & [128, 256] & 128 \\
MIXER\_INIT\_SCALE & $1 \times 10^{-3}$ & $1 \times 10^{-3}$ & $1 \times 10^{-3}$ \\
ENV\_KWARGS &  &  &  \\
\quad encoding\_type & none & none & none \\
\quad include\_extra\_observations &  &  &  \\
\qquad segment\_lengths & True & True & True \\
\qquad volumes & True & True & True \\
\qquad capacity & False & False & False \\
REW\_SCALE & $1 \times 10^{-9}$ & $1 \times 10^{-9}$ & $1 \times 10^{-9}$ \\
\bottomrule
\end{tabular}
\end{table}

\begin{table}[H]
\centering
\caption{MAPPO hyperparameters: pilot runs, hyperparameter tuning search space (on \texttt{Cologne}), and selected final-run configuration.}
\label{tab:mappo_hypers}
\footnotesize
\begin{tabular}{@{}llll@{}}
\toprule
Hyperparameter & Pilot & Search space & Selected \\
\midrule
TOTAL\_TIMESTEPS & $50 \times 10^{6}$ & $50 \times 10^{6}$ & $50 \times 10^{6}$ \\
NUM\_ENVS & 64 & [64, 128] & 64 \\
LR & $2.5 \times 10^{-4}$ & $\left[ 5 \times 10^{-4},\ 2.5 \times 10^{-4},\ 1 \times 10^{-4} \right]$ & $2.5 \times 10^{-4}$ \\
UPDATE\_EPOCHS & 4 & [4, 8] & 8 \\
NUM\_MINIBATCHES & 2 & [2, 4] & 2 \\
REWARD\_STANDARDIZATION & True & True & True \\
MAX\_GRAD\_NORM & 0.5 & 0.5 & 0.5 \\
ENT\_COEF & 0.01 & $1 \times 10^{-3}$ & $1 \times 10^{-3}$ \\
NUM\_STEPS & 256 & [128, 256] & 256 \\
GAE\_LAMBDA & 0.95 & [0.95, 0.98] & 0.95 \\
CLIP\_EPS & 0.2 & [0.1, 0.2] & 0.1 \\
ACTIVATION & relu & relu & relu \\
VF\_COEF & 0.5 & 0.5 & 0.5 \\
GRU\_HIDDEN\_DIM & 128 & 128 & 128 \\
GAMMA & 0.99 & 0.99 & 0.99 \\
ANNEAL\_LR & False & False & False \\
SCALE\_CLIP\_EPS & False & False & False \\
ENV\_KWARGS &  &  &  \\
\quad encoding\_type & none & none & none \\
\quad include\_extra\_observations &  &  &  \\
\qquad segment\_lengths & True & True & True \\
\qquad volumes & True & True & True \\
\qquad capacity & False & False & False \\
\bottomrule
\end{tabular}
\end{table}

\begin{table}[H]
\centering
\caption{IPPO hyperparameters: pilot runs, hyperparameter tuning search space (on \texttt{Cologne}), and selected final-run configuration.}
\label{tab:ippo_hypers}
\footnotesize
\begin{tabular}{@{}llll@{}}
\toprule
Hyperparameter & Pilot & Search space & Selected \\
\midrule
TOTAL\_TIMESTEPS & $50 \times 10^{6}$ & $50 \times 10^{6}$ & $50 \times 10^{6}$ \\
NUM\_ENVS & 64 & [64, 128] & 64 \\
LR & $5 \times 10^{-4}$ & $\left[ 5 \times 10^{-4},\ 2.5 \times 10^{-4},\ 1 \times 10^{-4} \right]$ & $1 \times 10^{-4}$ \\
UPDATE\_EPOCHS & 4 & [4, 8] & 8 \\
NUM\_MINIBATCHES & 2 & [2, 4] & 4 \\
REWARD\_STANDARDIZATION & True & True & True \\
MAX\_GRAD\_NORM & 0.5 & 0.5 & 0.5 \\
ENT\_COEF & $1 \times 10^{-3}$ & $1 \times 10^{-3}$ & $1 \times 10^{-3}$ \\
NUM\_STEPS & 256 & [128, 256] & 128 \\
GAE\_LAMBDA & 0.98 & [0.95, 0.98] & 0.98 \\
CLIP\_EPS & 0.2 & [0.1, 0.2] & 0.1 \\
ACTIVATION & relu & relu & relu \\
VF\_COEF & 0.5 & 0.5 & 0.5 \\
GRU\_HIDDEN\_DIM & 128 & 128 & 128 \\
GAMMA & 0.99 & 0.99 & 0.99 \\
ANNEAL\_LR & False & False & False \\
SCALE\_CLIP\_EPS & False & False & False \\
ENV\_KWARGS &  &  &  \\
\quad encoding\_type & none & none & none \\
\quad include\_extra\_observations &  &  &  \\
\qquad segment\_lengths & True & True & True \\
\qquad volumes & True & True & True \\
\qquad capacity & False & False & False \\
\bottomrule
\end{tabular}
\end{table}

\clearpage

\clearpage

\subsection{Computational resources}
\label{app:computational_resources}

\paragraph{GPU resources}
In total, approximately \valuetotalgputext{} GPU-hours (\valuetotalgpudays{} GPU-days) were consumed across all experiments. Table~\ref{tab:compute_accounting} provides a breakdown by experimental stage, environment, and algorithm, covering pilot runs, hyperparameter tuning, and final runs. Experiments were conducted across several GPU-equipped compute clusters using a range of NVIDIA accelerators, including V100, RTX 6000 Ada, A100, and H100 GPUs. Because runs were distributed across heterogeneous hardware, GPU-hours should be interpreted as an approximate measure of total compute usage rather than as directly comparable computational cost across algorithms or environments. All reported speedups were measured on NVIDIA RTX 4090 accelerators; full timing methodology and additional details are provided in Appendix D.1 and Appendix D.2. NVIDIA V100 GPUs can exhibit limited non-deterministic behavior in certain operations despite fixed random seeds; enforcing deterministic execution via XLA configuration flags typically incurs a performance penalty and was not enabled in our experiments \citep{jax_github_10674}.

\paragraph{Storage}
The checkpointed model parameters for each algorithm–environment combination required approximately 779\,MB of storage in total and are uploaded to Zenodo for public access via \href{\zenodolink}{this link}\footnote{\anywhereurl{\zenodolink}}.

\begin{table}[htbp]
\centering
\caption{GPU compute usage by stage and environment. The experiments required approximately 3,625 GPU-hours (151 GPU-days) in total. Because algorithms and environments were run on different GPU models, these values provide an approximate measure of total compute usage rather than directly comparable computational costs.}
\label{tab:compute_accounting}
\resizebox{\linewidth}{!}{%
\begin{tabular}{@{}lrrrrr@{}}
\toprule
Environment & VDN & QMIX & MAPPO & IPPO & Total \\
\midrule
\multicolumn{6}{c}{\textbf{Pilot runs} -- 3 envs $\times$ 3 seeds/alg} \\
\texttt{ToyExample}, \texttt{Cologne}, \texttt{CologneBonnDusseldorf} & 188.52 & 191.55 & 42.39 & 32.95 & 455.41 \\
\midrule
\multicolumn{6}{c}{\textbf{Hyperparameter tuning} -- 50 configs $\times$ 3 seeds/alg} \\
\texttt{Cologne} & 167.15 & 502.18 & 406.00 & 244.28 & 1319.61 \\
\midrule
\multicolumn{6}{c}{\textbf{Final runs} -- 10 seeds/env/alg} \\
\texttt{ToyExample} & 41.75 & 20.33 & 17.44 & 15.14 & 94.67 \\
\texttt{ToyExample-unconstrained} & 41.31 & 19.96 & 17.44 & 15.10 & 93.82 \\
\texttt{Cologne} & 33.35 & 28.89 & 36.77 & 27.43 & 126.43 \\
\texttt{Cologne-critical} & 35.62 & 28.77 & 36.59 & 27.54 & 128.52 \\
\texttt{Cologne-moderate} & 33.19 & 27.08 & 36.60 & 27.50 & 124.36 \\
\texttt{Cologne-unconstrained} & 33.26 & 23.20 & 36.85 & 27.27 & 120.58 \\
\texttt{CologneBonnDusseldorf} & 135.11 & 174.86 & 113.76 & 159.73 & 583.46 \\
\texttt{CologneBonnDusseldorf-unconstrained} & 138.79 & 172.63 & 112.64 & 153.75 & 577.81 \\
\midrule
\textbf{Total} & \textbf{848.05} & \textbf{1189.45} & \textbf{856.48} & \textbf{730.70} & \textbf{\valuetotalgpunumber{}} \\
\bottomrule
\end{tabular}
}
\end{table}

\clearpage

\section{Additional results}
\label{app:additional_results}

In Tables~\ref{tab:best_checkpoints} and~\ref{tab:best_model_cologne_budget_scenarios}, we list the recorded highest normalized expected return relative to the heuristic baseline for each algorithm and environment over ten runs with different random seeds.
\begin{table}[h]
  \caption{Best checkpoint performance per seed according to normalized expected return ($\Delta \bar{R}^\pi_0$ \%) and IQR, by environment and algorithm. Constrained and unconstrained scenarios are shown side by side. $\text{H}_\text{PS}$ is the reference (0\%) and is given with its 95\% CI; its expected return is shown in grey. Within each column, seeds are ranked by performance, so a row does not correspond to the same seed across algorithms.}
  \label{tab:best_checkpoints}
  \centering
  \small
  \setlength{\tabcolsep}{4pt}
  \renewcommand{\arraystretch}{1.10}
  \resizebox{\ifdim\width>\textwidth\textwidth\else\width\fi}{!}{%
  \begin{tabular}{@{}crrrrrr@{\hspace{16pt}}rrrr@{}}
    \toprule
    & & \multicolumn{5}{c}{\textbf{Constrained}} & \multicolumn{4}{c}{\textbf{Unconstrained}} \\
    \cmidrule(lr){3-7} \cmidrule(lr){8-11}
    \thead{\textbf{Environment}} & \thead{\textbf{Rank}} & \thead{\textbf{$\text{VDN}_{\text{BA}}$}} & \thead{\textbf{VDN}} & \thead{\textbf{QMIX}} & \thead{\textbf{MAPPO}} & \thead{\textbf{IPPO}} & \thead{\textbf{VDN}} & \thead{\textbf{QMIX}} & \thead{\textbf{MAPPO}} & \thead{\textbf{IPPO}} \\
    \midrule
    \multirow{12}{*}{{\shortstack[c]{\textbf{ToyExample}}}}
    & $\text{H}_\text{PS}$ & \multicolumn{5}{c}{0.00\% \; {[-0.60\,, 0.65]} \quad {\footnotesize $-473.98\text{M}$}} & \multicolumn{4}{c}{0.00\% \; {[-0.40\,, 0.37]} \quad {\footnotesize $-137.06\text{M}$}} \\
    \cmidrule(lr){2-11}
    & 1  & +16.39 & +14.34 & +14.68 & +14.31 & +11.91 & +2.45 & +2.90 & +2.35 & +1.73 \\
    & 2  & +16.35 & +14.10 & +14.47 & +14.09 & +11.33 & +2.06 & +2.60 & +2.11 & +1.72 \\
    & 3  & +16.28 & +14.07 & +14.39 & +13.74 & +11.08 & +1.92 & +2.51 & +2.06 & +1.71 \\
    & 4  & +16.16 & +14.05 & +13.99 & +13.48 & +11.04 & +1.91 & +2.48 & +1.97 & +1.66 \\
    & 5  & +16.13 & +13.80 & +13.95 & +13.19 & +10.07 & +1.87 & +2.46 & +1.92 & +1.65 \\
    & 6  & +16.04 & +13.79 & +13.90 & +13.07 & +9.98 & +1.86 & +2.44 & +1.90 & +1.64 \\
    & 7  & +15.87 & +13.76 & +13.83 & +13.03 & +9.93 & +1.75 & +2.41 & +1.87 & +1.64 \\
    & 8  & +15.77 & +13.72 & +13.80 & +12.96 & +9.63 & +1.68 & +2.41 & +1.85 & +1.57 \\
    & 9  & +15.76 & +13.69 & +13.31 & +12.87 & +8.82 & +1.64 & +2.21 & +1.83 & +1.54 \\
    & 10 & +15.75 & +13.67 & +13.19 & +12.41 & +8.42 & +1.47 & +0.33 & +1.77 & +1.18 \\
    \cmidrule(lr){2-11}
    & \textbf{IQR} & \textbf{0.45} & \textbf{0.34} & \textbf{0.49} & \textbf{0.70} & \textbf{1.36} & \textbf{0.21} & \textbf{0.10} & \textbf{0.18} & \textbf{0.11} \\
    \addlinespace[2pt]
    \midrule
    \addlinespace[2pt]
    \multirow{12}{*}{{\shortstack[c]{\textbf{Cologne}}}}
    & $\text{H}_\text{PS}$ & \multicolumn{5}{c}{0.00\% \; {[-0.34\,, 0.33]} \quad {\footnotesize $-12.53\text{B}$}} & \multicolumn{4}{c}{0.00\% \; {[-0.20\,, 0.21]} \quad {\footnotesize $-3.85\text{B}$}} \\
    \cmidrule(lr){2-11}
    & 1  & +18.81 & +17.10 & +17.25 & +12.29 & +2.84 & -0.55 & +0.62 & +0.53 & +0.28 \\
    & 2  & +18.68 & +16.46 & +16.46 & +9.87 & +1.17 & -0.77 & +0.56 & +0.36 & +0.08 \\
    & 3  & +18.66 & +16.02 & +16.34 & +9.61 & -0.44 & -0.92 & +0.49 & +0.23 & +0.07 \\
    & 4  & +18.05 & +15.79 & +16.34 & +8.58 & -1.85 & -1.20 & +0.49 & +0.17 & +0.04 \\
    & 5  & +17.99 & +15.79 & +16.08 & +8.06 & -2.14 & -1.63 & +0.48 & +0.15 & +0.02 \\
    & 6  & +17.93 & +15.21 & +16.06 & +7.73 & -4.17 & -1.70 & +0.27 & +0.04 & -0.01 \\
    & 7  & +17.44 & +15.16 & +15.41 & +5.92 & -5.32 & -2.04 & +0.27 & +0.02 & -0.04 \\
    & 8  & +15.80 & +12.91 & +15.31 & +5.76 & -5.76 & -3.82 & -0.71 & -0.03 & -0.06 \\
    & 9  & +14.50 & +12.31 & +14.79 & +5.09 & -7.14 & -4.36 & -1.35 & -0.26 & -0.16 \\
    & 10 & +14.09 & +11.15 & +13.94 & +1.66 & -7.76 & -4.61 & -1.58 & -0.47 & -0.32 \\
    \cmidrule(lr){2-11}
    & \textbf{IQR} & \textbf{2.30} & \textbf{2.49} & \textbf{1.00} & \textbf{3.56} & \textbf{4.86} & \textbf{2.39} & \textbf{0.95} & \textbf{0.23} & \textbf{0.11} \\
    \addlinespace[2pt]
    \midrule
    \addlinespace[2pt]
    \multirow{12}{*}{{\shortstack[c]{\textbf{CologneBonn-} \\ \textbf{Dusseldorf}}}}
    & $\text{H}_\text{PS}$ & \multicolumn{5}{c}{0.00\% \; {[-0.26\,, 0.28]} \quad {\footnotesize $-43.81\text{B}$}} & \multicolumn{4}{c}{0.00\% \; {[-0.15\,, 0.16]} \quad {\footnotesize $-14.67\text{B}$}} \\
    \cmidrule(lr){2-11}
    & 1  & +22.64 & +20.40 & +24.11 & +11.67 & +5.01 & -5.69 & -0.07 & -1.39 & -1.38 \\
    & 2  & +21.42 & +17.39 & +23.96 & +11.31 & -3.82 & -11.24 & -0.88 & -1.49 & -1.40 \\
    & 3  & +20.90 & +16.30 & +23.66 & +10.23 & -5.40 & -36.66 & -1.18 & -1.61 & -1.42 \\
    & 4  & +20.88 & +15.70 & +23.66 & +9.92 & -5.58 & -42.77 & -1.30 & -1.79 & -1.47 \\
    & 5  & +19.32 & +15.65 & +23.56 & +9.70 & -9.05 & -58.33 & -2.00 & -1.92 & -1.54 \\
    & 6  & +18.53 & +15.54 & +19.28 & +9.26 & -9.86 & -77.23 & -2.52 & -2.03 & -1.59 \\
    & 7  & +18.35 & +14.78 & +18.93 & +7.95 & -11.05 & -77.52 & -3.79 & -2.19 & -1.59 \\
    & 8  & +17.42 & +12.68 & +17.86 & +6.13 & -16.11 & -77.61 & -5.93 & -2.46 & -1.78 \\
    & 9  & +14.85 & +11.19 & +17.41 & +5.12 & -18.23 & -77.74 & -6.75 & -2.62 & -1.91 \\
    & 10 & +14.42 & +9.51 & +16.03 & +3.07 & -34.96 & -78.23 & -9.75 & -3.33 & -2.41 \\
    \cmidrule(lr){2-11}
    & \textbf{IQR} & \textbf{3.24} & \textbf{2.94} & \textbf{5.53} & \textbf{3.56} & \textbf{9.41} & \textbf{39.40} & \textbf{4.19} & \textbf{0.74} & \textbf{0.30} \\
    \bottomrule
  \end{tabular}
  }
\end{table}
\begin{table}[h]
  \caption{Best checkpoint performance per seed according to normalized expected return ($\Delta \bar{R}^\pi_0$ \%) and IQR, by algorithm, for different \texttt{Cologne} budget scenarios. $\text{H}_\text{PS}$ is the reference (0\%) and is given with its 95\% CI; its expected return is shown in grey. Within each column, seeds are ranked by performance, so a row does not correspond to the same seed across algorithms. $\text{VDN}_{\text{BA}}$ is a modified VDN policy discussed in Section~\ref{subsec:open_challenge}.}
  \label{tab:best_model_cologne_budget_scenarios}
  \centering
  \small
  \setlength{\tabcolsep}{4pt}
  \renewcommand{\arraystretch}{1.15}
  \resizebox{\ifdim\width>\textwidth\textwidth\else\width\fi}{!}{%
  \begin{tabular}{@{}crrrrrr@{\hspace{16pt}}rrrrr@{}}
    \toprule
    & & \multicolumn{5}{c}{\textbf{Unconstrained}} & \multicolumn{5}{c}{\textbf{Moderate (300M)}} \\
    \cmidrule(lr){3-7} \cmidrule(lr){8-12}
    \thead{\textbf{Environment}} & \thead{\textbf{Rank}} & \thead{\textbf{$\text{VDN}_{\text{BA}}$}} & \thead{\textbf{VDN}} & \thead{\textbf{QMIX}} & \thead{\textbf{MAPPO}} & \thead{\textbf{IPPO}} & \thead{\textbf{$\text{VDN}_{\text{BA}}$}} & \thead{\textbf{VDN}} & \thead{\textbf{QMIX}} & \thead{\textbf{MAPPO}} & \thead{\textbf{IPPO}} \\
    \midrule
    \multirow{25}{*}{{\shortstack[c]{\textbf{Cologne}}}}
    & $\text{H}_\text{PS}$ & \multicolumn{5}{c}{0.00\% \; {[-0.20\,, 0.21]} \quad {\footnotesize $-3.85\text{B}$}} & \multicolumn{5}{c}{0.00\% \; {[-0.57\,, 0.61]} \quad {\footnotesize $-5.78\text{B}$}} \\
    \cmidrule(lr){2-12}
    & 1  & -- & -0.55 & +0.62 & +0.53 & +0.28 & +24.07 & +21.80 & +22.38 & +22.63 & +21.06 \\
    & 2  & -- & -0.77 & +0.56 & +0.36 & +0.08 & +23.95 & +21.74 & +22.30 & +22.37 & +20.62 \\
    & 3  & -- & -0.92 & +0.49 & +0.23 & +0.07 & +23.79 & +21.70 & +22.20 & +22.32 & +20.32 \\
    & 4  & -- & -1.20 & +0.49 & +0.17 & +0.04 & +23.69 & +21.67 & +22.16 & +22.28 & +20.02 \\
    & 5  & -- & -1.63 & +0.48 & +0.15 & +0.02 & +23.65 & +21.60 & +21.91 & +21.43 & +19.97 \\
    & 6  & -- & -1.70 & +0.27 & +0.04 & -0.01 & +23.55 & +21.33 & +21.78 & +20.95 & +19.88 \\
    & 7  & -- & -2.04 & +0.27 & +0.02 & -0.04 & +23.30 & +21.32 & +21.77 & +20.83 & +19.33 \\
    & 8  & -- & -3.82 & -0.71 & -0.03 & -0.06 & +23.28 & +21.30 & +21.70 & +20.40 & +19.19 \\
    & 9  & -- & -4.36 & -1.35 & -0.26 & -0.16 & +23.07 & +21.21 & +21.55 & +20.26 & +18.22 \\
    & 10 & -- & -4.61 & -1.58 & -0.47 & -0.32 & +22.93 & +21.06 & +19.42 & +19.52 & +17.90 \\
    \cmidrule(lr){2-12}
    & \textbf{IQR} & -- & \textbf{2.39} & \textbf{0.95} & \textbf{0.23} & \textbf{0.11} & \textbf{0.48} & \textbf{0.39} & \textbf{0.47} & \textbf{1.80} & \textbf{1.02} \\
    \addlinespace[2pt]
    \cmidrule(lr){2-12}
    \addlinespace[2pt]
    & & \multicolumn{5}{c}{\textbf{Limited (200M)}} & \multicolumn{5}{c}{\textbf{Critical (150M)}} \\
    \cmidrule(lr){3-7} \cmidrule(lr){8-12}
    & $\text{H}_\text{PS}$ & \multicolumn{5}{c}{0.00\% \; {[-0.34\,, 0.33]} \quad {\footnotesize $-12.53\text{B}$}} & \multicolumn{5}{c}{0.00\% \; {[-0.27\,, 0.26]} \quad {\footnotesize $-17.03\text{B}$}} \\
    \cmidrule(lr){2-12}
    & 1  & +18.81 & +17.10 & +17.25 & +12.29 & +2.84 & +14.31 & +13.07 & +12.40 & +10.66 & -5.78 \\
    & 2  & +18.68 & +16.46 & +16.46 & +9.87 & +1.17 & +13.06 & +11.13 & +12.21 & +10.44 & -6.76 \\
    & 3  & +18.66 & +16.02 & +16.34 & +9.61 & -0.44 & +12.87 & +10.96 & +12.15 & +10.40 & -6.95 \\
    & 4  & +18.05 & +15.79 & +16.34 & +8.58 & -1.85 & +12.51 & +10.77 & +12.09 & +9.98 & -7.62 \\
    & 5  & +17.99 & +15.79 & +16.08 & +8.06 & -2.14 & +12.32 & +10.35 & +11.32 & +9.85 & -8.00 \\
    & 6  & +17.93 & +15.21 & +16.06 & +7.73 & -4.17 & +12.11 & +10.03 & +11.13 & +9.18 & -9.51 \\
    & 7  & +17.44 & +15.16 & +15.41 & +5.92 & -5.32 & +11.99 & +10.01 & +10.90 & +9.03 & -9.52 \\
    & 8  & +15.80 & +12.91 & +15.31 & +5.76 & -5.76 & +11.82 & +9.75 & +10.77 & +8.70 & -10.01 \\
    & 9  & +14.50 & +12.31 & +14.79 & +5.09 & -7.14 & +11.61 & +8.98 & +9.69 & +8.12 & -11.38 \\
    & 10 & +14.09 & +11.15 & +13.94 & +1.66 & -7.76 & +9.23 & +6.83 & +9.25 & +6.98 & -14.24 \\
    \cmidrule(lr){2-12}
    & \textbf{IQR} & \textbf{2.30} & \textbf{2.49} & \textbf{1.00} & \textbf{3.56} & \textbf{4.86} & \textbf{0.92} & \textbf{1.10} & \textbf{1.33} & \textbf{1.51} & \textbf{2.77} \\
    \bottomrule
  \end{tabular}
  }
\end{table}

\clearpage

\subsection{Training curves}
\begin{figure}[h]
    \centering
    \includegraphics[width=0.95\linewidth]{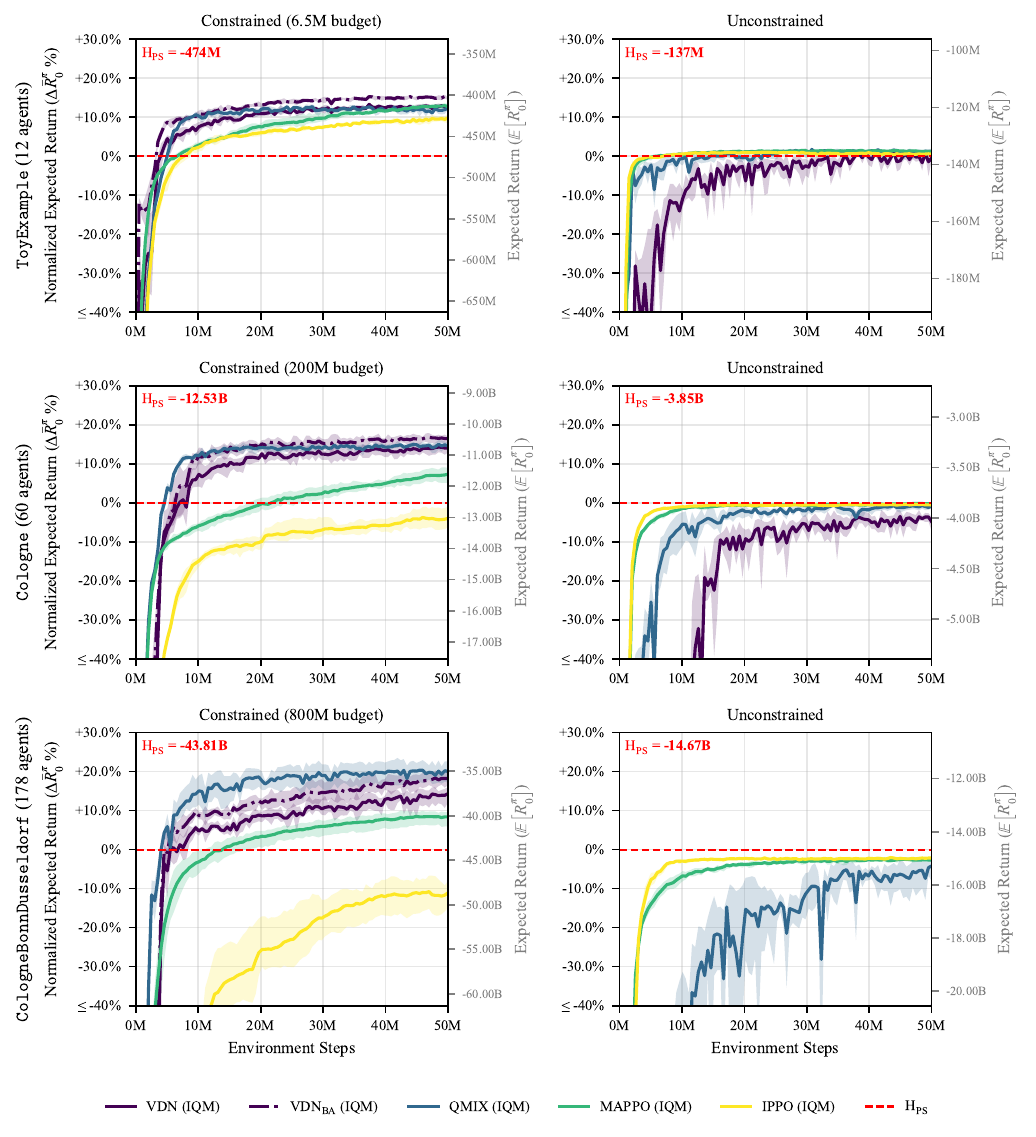}
    \caption{Learning curves for \texttt{ToyExample}, \texttt{Cologne}, and \texttt{CologneBonnDusseldorf}, with the budget-constrained scenario on the left and the unconstrained scenario on the right. Each curve shows the interquartile mean (IQM) over ten training seeds of the expected return $\mathbb{E}\left[R_0^\pi\right]$ at each checkpoint, where every checkpoint was evaluated over 10{,}000 episodes. The shaded area denotes the interquartile range. The left axis gives the return relative to the heuristic $\text{H}_\text{PS}$ (dashed line at 0\%), and the right axis gives the corresponding absolute expected return. Values below $-40\%$ are clipped.}
    \label{fig:combined_training_curves_1}
\end{figure}

\begin{figure}
    \centering
    \includegraphics[width=1\linewidth]{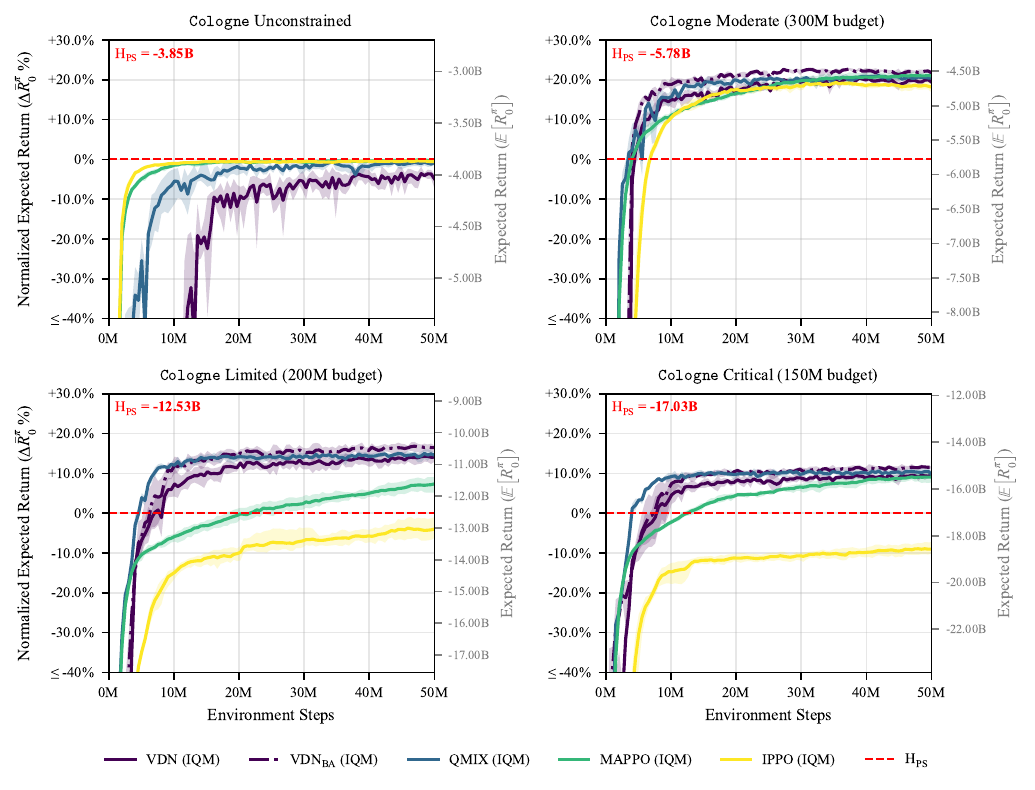}
    \caption{Learning curves for \texttt{Cologne} under four budget scenarios: unconstrained (infinite budget), moderate (300M), limited (200M), and critical (150M). Each curve shows the interquartile mean (IQM) over ten training seeds of the expected return $\mathbb{E}\left[R_0^\pi\right]$ at each checkpoint, where every checkpoint was re-evaluated over 10{,}000 episodes. The shaded area denotes the interquartile range. The left axis gives the return relative to the heuristic $\text{H}_\text{PS}$ (dashed line at 0\%) for that budget scenario, and the right axis gives the corresponding absolute expected return. Values below $-40\%$ are clipped.}
    \label{fig:combined_training_curves_2}
\end{figure}

In Figures~\ref{fig:combined_training_curves_1}~and~\ref{fig:combined_training_curves_2}, we represent the learning curves corresponding to the investigated MARL algorithms in the \texttt{ToyExample}, \texttt{Cologne}, and \texttt{CologneBonnDusseldorf} maps for constrained and unconstrained budget configurations.

\subsection{Hyperparameter sensitivity of VDN}
\label{app:vdn_hyperparameter_sensitivity}
\begin{figure}[t]
    \centering
    \includegraphics[width=\linewidth]{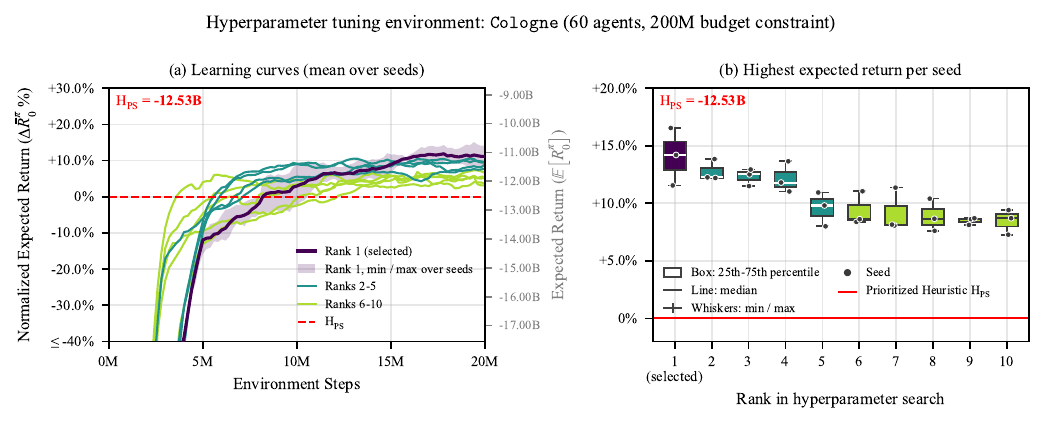}
    \caption{Normalized expected return, $\Delta \bar{R}^{\pi}_0 \%$, in the VDN hyperparameter search on the budget-constrained \texttt{Cologne} environment, in which 50 hyperparameter combinations were each trained with 3 seeds for $20\times10^6$ environment steps. (a)~Learning curves, averaged over seeds. (b)~Highest recorded expected return of each seed; combinations are ranked by their mean over seeds. Rank~1 is the configuration used in the main results, and the hyperparameters of ranks~1--5 are listed in Table~\ref{tab:vdn_cbd_unconstrained_configs}.}
    \label{fig:vdn_tuning_cologne}
\end{figure}

As shown in Section~\ref{sec:results}, VDN outperforms the heuristic baseline in all finite-budget environments but achieves a lower expected return than the baseline in the unconstrained \texttt{CologneBonnDusseldorf} environment (Figure~\ref{fig:average_returns_boxplot}).
To examine this result further, we re-evaluate additional configurations from the conducted hyperparameter search.
Following our protocol,  the hyperparameters are tuned on the budget-constrained \texttt{Cologne} environment (Appendix~\ref{app:experimental_protocol_details}).
For each algorithm, policies are trained with each of the 50 randomly selected hyperparameter configurations using three seeds, and the highest expected return across checkpoints is recorded for each run. Configurations are ranked by the mean of these best-checkpoint returns over the three training seeds, and the top-ranked configuration (rank~1) is reported in the main results.
Figure~\ref{fig:vdn_tuning_cologne} shows the expected returns of the ten highest-ranked VDN configurations in the budget-constrained \texttt{Cologne} environment.

\begin{figure}[h!]
    \centering
    \begin{minipage}[t]{0.49\linewidth}
        \vspace{0pt}
        \centering
        \includegraphics[width=\linewidth]{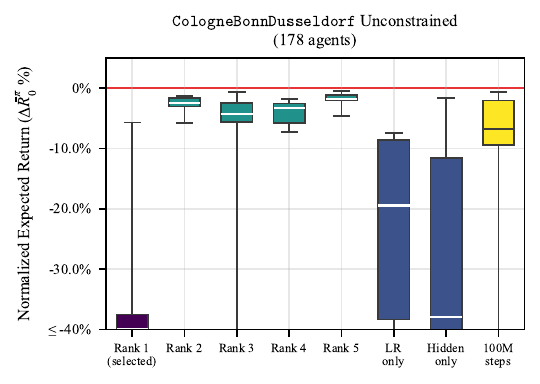}
        \caption{Ranks~1--5 are the top configurations of the hyperparameter search on \texttt{Cologne} (Figure~\ref{fig:vdn_tuning_cologne}); the other three modify rank~1 (Table~\ref{tab:vdn_cbd_unconstrained_configs}). Boxplots show the highest recorded expected return of each of the 10 training seeds.}
        \label{fig:vdn_cbd_unconstrained}
    \end{minipage}\hfill
    \begin{minipage}[t]{0.49\linewidth}
        \vspace{0pt}
        \captionof{table}{Hyperparameters of the VDN configurations in Figure~\ref{fig:vdn_cbd_unconstrained}. ``--'' marks a value equal to that of the selected configuration (rank~1, bold).}
        \label{tab:vdn_cbd_unconstrained_configs}
        \centering
        \footnotesize
        \setlength{\tabcolsep}{2pt}
        \renewcommand{\arraystretch}{1.6}
        \begin{tabular}{lccccc}
    \toprule
    \thead{Configuration} & \thead{LR} & \thead{Hidden\\size} & \thead{Target\\update} & \thead{Exploration\\steps} & \thead{Steps} \\
    \midrule
    \textbf{Rank 1} & $\mathbf{10^{-4}}$ & \textbf{512} & \textbf{10} & \textbf{4M} & \textbf{50M} \\
    Rank 2 & $5\times10^{-4}$ & 128 & 200 & -- & -- \\
    Rank 3 & $5\times10^{-4}$ & 128 & -- & -- & -- \\
    Rank 4 & $10^{-3}$ & 128 & 200 & -- & -- \\
    Rank 5 & $5\times10^{-4}$ & 128 & -- & 2M & -- \\
    \midrule
    LR only & $10^{-3}$ & -- & -- & -- & -- \\
    Hidden only & -- & 128 & -- & -- & -- \\
    100M steps & -- & -- & -- & -- & 100M \\
    \bottomrule
\end{tabular}

    \end{minipage}
\end{figure}

\begin{wrapfigure}[18]{r}{0.6\linewidth}
    \centering
    \vspace{-2em}
    \includegraphics[width=\linewidth]{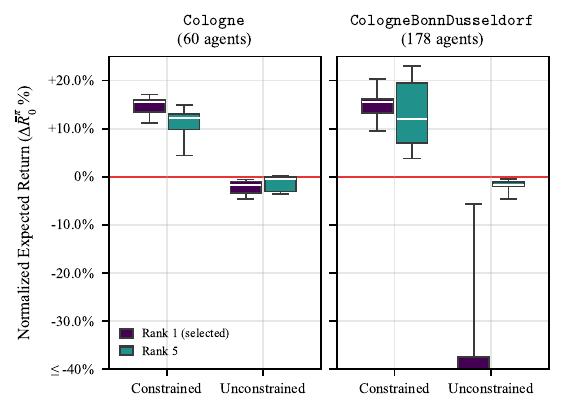}
    \vspace{-1.8em}
    \caption{Across 10 training seeds, rank~5 outperforms the selected configuration (rank~1) only in the unconstrained environments.}
    \label{fig:vdn_hyperparameter_sensitivity}
    \vspace{-1.5em}
\end{wrapfigure}

In the unconstrained \texttt{CologneBonnDusseldorf} environment, we then train and evaluate VDN using the configurations ranked 2 to 5, as well as variants of the rank-1 configuration (Figure~\ref{fig:vdn_cbd_unconstrained} and Table~\ref{tab:vdn_cbd_unconstrained_configs}).
All four alternative configurations achieve expected returns close to the heuristic baseline, with median normalized expected return between $-4.3\%$ and $-1.8\%$ compared with $-67.8\%$ for the rank-1 configuration.
Compared with the rank-1 configuration, all four use a smaller hidden layer and a higher learning rate.
To disentangle the two effects, we apply them individually to the rank-1 configuration.
Neither change in isolation results in a higher expected return: reducing only the hidden size yields a median normalized expected return of $-57.7\%$, and raising only the learning rate yields $-19.4\%$.
Training the rank-1 configuration for $100\times10^6$ instead of $50\times10^6$ environment steps improves the median normalized expected return to $-6.7\%$, with a training seed yielding $-44.6\%$.
These results indicate that VDN's lower expected return may be attributable to the selected hyperparameter configuration.
However, the hyperparameter configurations that achieve higher expected returns in the unconstrained \texttt{CologneBonnDusseldorf} environment achieve lower expected returns under budget constraints (Figure~\ref{fig:vdn_hyperparameter_sensitivity}).
Hyperparameters selected in one environment may therefore not transfer to others, highlighting robustness to hyperparameter selection as an open challenge (Section~\ref{subsec:open_challenge}).

\newpage
In Figure~\ref{fig:vdn_hyperparameter_sensitivity}, we compare the selected configuration (rank~1) with the rank-5 configuration, in \texttt{Cologne} and \texttt{CologneBonnDusseldorf}, with and without the budget constraint.
In unconstrained \texttt{CologneBonnDusseldorf}, the median normalized expected return of the selected configuration drops to $-67.8\%$, while rank~5 achieves $-1.8\%$, close to the heuristic baseline, indicating that the low expected return may be attributed to the selected hyperparameters.
Under budget constraints, however, rank~5 yields lower median normalized expected return: $+12.3\%$ instead of $+15.5\%$ in \texttt{Cologne} and $+12.0\%$ instead of $+15.6\%$ in \texttt{CologneBonnDusseldorf}.
In unconstrained \texttt{Cologne}, both achieve expected returns comparable to the baseline.

\subsection{Additional heuristic baselines}
Table~\ref{tab:heuristic_results} reports the expected return \( \mathbb{E}[R_0^\pi] \) for the tested expert-based heuristic policies. The displayed policies include generic heuristics such as \textit{always routine inspection}, \textit{always minor repair}, and a uniform \textit{random} policy. Finally, the best-performing heuristic, referred to as \(\text{H}_\text{PS}\), makes use of action and top-k prioritization based on segment features as described in \ref{subsubsec:action_prioritization_heuristic} in addition to the \textit{inspection-based} policy, in the case of imminent budget overrun. The relevant policy parameters are detailed in Table~\ref{tab:heuristic_parameters}.

\begin{table}[h]
  \caption{Expected return ($10^9$) of the expert-based heuristic policies, with standard deviation in parentheses. The best heuristic per environment is in bold. Always routine inspections is unaffected by the budget; always minor repair beats it only when the budget truncates its over-spending.}
  \label{tab:heuristic_results}
  \centering
  \small
  \setlength{\tabcolsep}{4pt}
  \renewcommand{\arraystretch}{1.2}
  \resizebox{\textwidth}{!}{%
  \begin{tabular}{@{}clrrrr@{}}
    \toprule
    \thead{\textbf{Environment}} & \thead{\textbf{Budget}} & \thead{\textbf{Always routine} \\ \textbf{inspections}} & \thead{\textbf{Random} \\ \textbf{actions}} & \thead{\textbf{Always minor} \\ \textbf{repair}} & \thead{\textbf{Prioritized} \\ \textbf{segment-based} \\ \textbf{($\text{H}_\text{PS}$)}} \\
    \midrule
    \multirow{2}{*}{{\shortstack[c]{\textbf{ToyExample}}}}
    & unconstrained & $-1.08$ (0.16) & $-0.61$ (0.12) & $-1.48$ (0.02) & $\mathbf{-0.14}$ (0.03) \\
    & constrained & $-1.08$ (0.16) & $-0.91$ (0.19) & $-0.91$ (0.20) & $\mathbf{-0.47}$ (0.15) \\
    \midrule
    \addlinespace[4pt]
    \multirow{4}{*}{{\shortstack[c]{\textbf{Cologne}}}}
    & unconstrained & $-30.97$ (1.88) & $-17.58$ (1.97) & $-37.31$ (0.63) & $\mathbf{-3.85}$ (0.41) \\
    & moderate (300M) & $-30.97$ (1.88) & $-23.38$ (2.34) & $-22.72$ (2.40) & $\mathbf{-5.78}$ (1.69) \\
    & limited (200M) & $-30.97$ (1.88) & $-25.80$ (2.21) & $-25.74$ (2.23) & $\mathbf{-12.53}$ (2.17) \\
    & critical (150M) & $-30.97$ (1.88) & $-27.19$ (2.11) & $-27.18$ (2.13) & $\mathbf{-17.03}$ (2.29) \\
    \midrule
    \addlinespace[4pt]
    \multirow{2}{*}{{\shortstack[c]{\textbf{CologneBonn-} \\ \textbf{Dusseldorf}}}}
    & unconstrained & $-114.02$ (3.09) & $-83.86$ (5.41) & $-143.19$ (2.66) & $\mathbf{-14.67}$ (1.14) \\
    & constrained & $-114.02$ (3.09) & $-100.67$ (3.78) & $-100.34$ (3.76) & $\mathbf{-43.81}$ (6.12) \\
    \bottomrule
  \end{tabular}
  }
\end{table}
\begin{table}[h]
  \caption{Parameters of the best prioritized segment-based heuristic ($\text{H}_\text{PS}$) per environment and budget: inspection interval $T^{\text{insp}}$, repair threshold $i_{\text{thres}}$ (Equation~\ref{eq:insp_based_minrep_insp_dn}), prioritization criterion $\xi$ and number of prioritized segments $k$. Without a budget, no prioritization is used (--).}
  \label{tab:heuristic_parameters}
  \centering
  \small
  \setlength{\tabcolsep}{4pt}
  \renewcommand{\arraystretch}{1.2}
  \resizebox{\ifdim\width>\textwidth\textwidth\else\width\fi}{!}{%
  \begin{tabular}{@{}clcclc@{}}
    \toprule
    \thead{\textbf{Environment}} & \thead{\textbf{Budget}} & \thead{$T^{\text{insp}}$} & \thead{$i_{\text{thres}}$} & \thead{\textbf{Prioritization} $\xi$} & \thead{$k$} \\
    \midrule
    \multirow{2}{*}{{\shortstack[c]{\textbf{ToyExample}}}}
    & unconstrained & 1 & 3 & -- & -- \\
    & constrained & 5 & 3 & highest base traffic volume & 7 \\
    \midrule
    \addlinespace[4pt]
    \multirow{4}{*}{{\shortstack[c]{\textbf{Cologne}}}}
    & unconstrained & 1 & 3 & -- & -- \\
    & moderate (300M) & 41 & 3 & lowest segment length & 60 \\
    & limited (200M) & 36 & 3 & lowest segment length & 54 \\
    & critical (150M) & 46 & 3 & lowest segment length & 50 \\
    \midrule
    \addlinespace[4pt]
    \multirow{2}{*}{{\shortstack[c]{\textbf{CologneBonn-} \\ \textbf{Dusseldorf}}}}
    & unconstrained & 1 & 3 & -- & -- \\
    & constrained & 31 & 3 & lowest segment length & 172 \\
    \bottomrule
  \end{tabular}
  }
\end{table}

\clearpage
\subsection{Detailed analysis of the Cologne network under the best VDN policy}

\begin{figure}[t]
    \vspace{-1.25cm}
    \centering
    \includegraphics[width=1\linewidth]{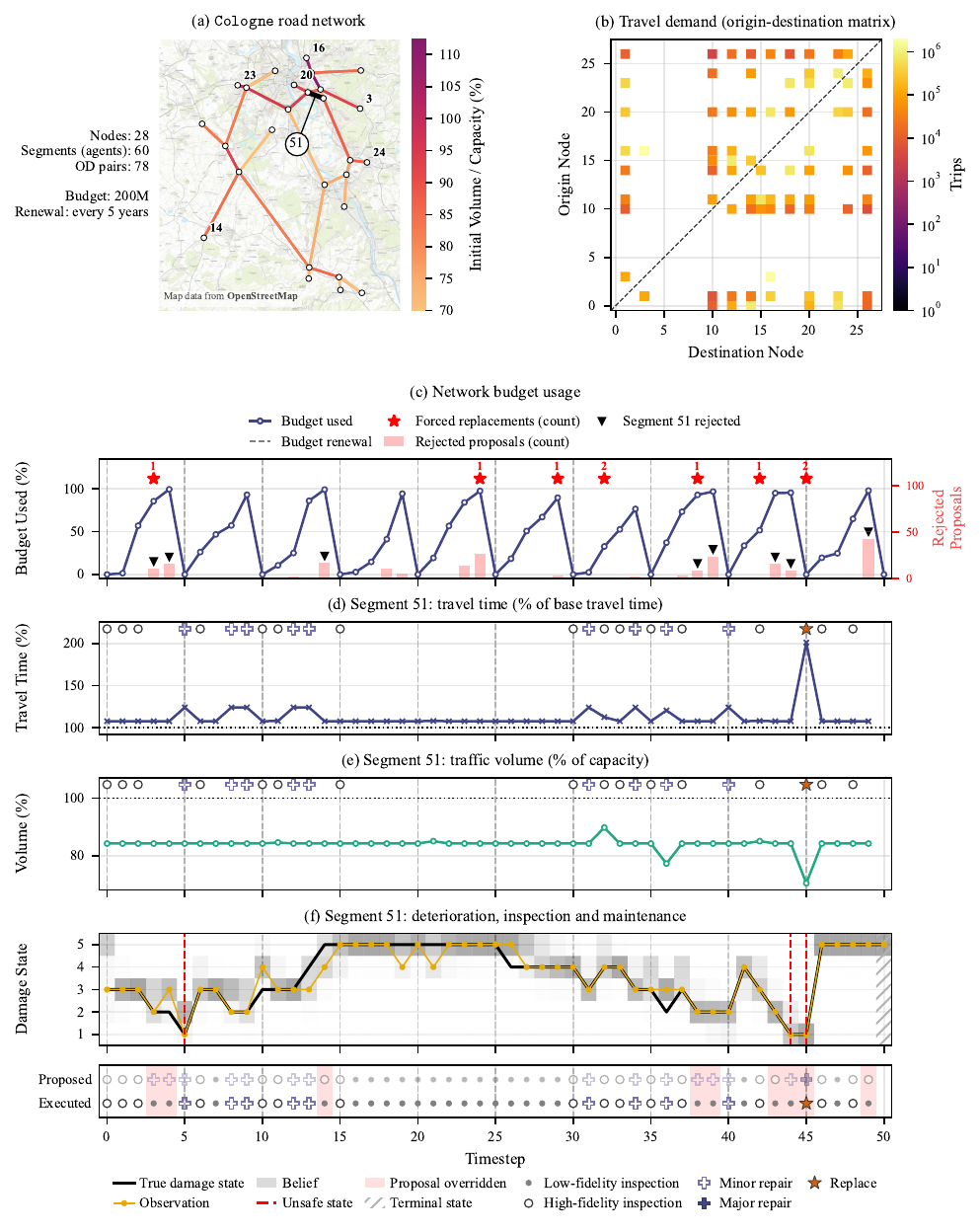}
    \vspace{-0.7cm}
    \caption{VDN policy performance on the \texttt{Cologne} network. Panel (a) shows the 28-node, 60-segment road network; panel (b) presents the corresponding origin–destination travel demand matrix. Panel (c) tracks network-level budget usage over time and highlights forced replacements and proposals rejected by the budget constraint. Panels (d)–(f) zoom into a representative segment (segment 51): panel (d) reports its travel time as a percentage of base travel time, panel (e) shows the corresponding traffic volume as a percentage of capacity, and panel (f) illustrates the deterioration trajectory together with inspection outcomes and maintenance actions, where lighter markers denote the agent’s proposed actions, and darker markers indicate the actions ultimately executed by the environment after enforcing budget  and forced-replacement constraints.}
    \label{fig:policy_realization}
\end{figure}

In Figure \ref{fig:policy_realization}, we present a representative rollout of the best-performing VDN policy in the \texttt{Cologne} environment, showcasing the deterioration dynamics and the interaction between maintenance decisions and traffic flow over time.

\textbf{Panel (a)} depicts the \texttt{Cologne} road network consisting of 28 nodes and 60 segments (each controlled by an agent), where edge colors indicate the initial traffic volume as a percentage of the segment capacity. Segment 51 is highlighted for detailed analysis in subsequent panels, and the six nodes with the highest travel demand are labeled.

\textbf{Panel (b)} presents the origin–destination matrix for the \texttt{Cologne} network, with cell intensities indicating the number of trips between origin–destination node pairs, illustrating the sparse and uneven distribution of travel demand across the network.

\textbf{Panel (c)} shows the consumption of the global network maintenance budget over time. The total budget of 200 million is renewed every 5 years (marked by vertical dashed gray lines). Red stars indicate timesteps when hard constraints triggered forced replacements of critically deteriorated segments. The number above each star indicates how many segments were affected at that timestep.  Light red bars show the number of proposed actions rejected by the budget constraint, with black markers where segment 51 is among them. At timestep 45, two such forced replacements occur, one of them on segment 51, which is analyzed in detail below.

\textbf{Panels (d)–(e)} show the travel time (as a percentage of base travel time) and traffic volume (as a percentage of capacity) on segment 51. Maintenance actions, such as minor repairs, lead to temporary spikes in travel time and, in some cases, reductions in traffic volume. The most pronounced effect occurs at timestep 45, where the forced, unscheduled replacement causes a sharp drop in traffic volume and a significant surge in travel time.

\textbf{Panel (f)} shows the deterioration, inspection, and maintenance history of segment 51. The true (unobservable) damage state and the agent's belief distribution over damage states are shown alongside inspection actions (routine and high-fidelity) and maintenance interventions (minor repair, major repair, and replacement). Red dashed lines indicate unsafe damage states that mandate immediate replacement. Actions \textit{proposed} by the VDN policy are semi-transparent, while executed actions are solid. For instance, at timestep 44, a proposed minor repair is rejected due to a global budget constraint and replaced by a routine inspection. Similar rejections occur at timesteps 3, 4, 14, 38, 39, 43, and 49—all occurring just before a budget renewal. At timestep 45, a forced replacement is triggered by the environment, as the segment is observed to be in an unsafe state for two consecutive timesteps. Although the VDN policy prescribes a major repair, it is overridden by the environment. This intervention directly impacts the traffic dynamics shown in the previous panels.

\typeout{get arXiv to do 4 passes: Label(s) may have changed. Rerun}
\end{document}